\pdfoutput=1
\documentclass[10pt,twocolumn,letterpaper]{article}

\usepackage[pagenumbers]{cvpr} %

\graphicspath{{./}{../}}

\usepackage{amsfonts}
\usepackage{algorithmic}
\usepackage{algorithm}
\usepackage{array}
\usepackage{textcomp}
\usepackage{verbatim}
\usepackage{multirow}
\usepackage{colortbl}
\usepackage{soul}
\usepackage{tikz}
\usepackage{circledsteps}

\newcommand{\method}{LENS}

\newtheorem{lemma}{Lemma}
\definecolor{cvprblue}{rgb}{0.21,0.49,0.74}
\definecolor{firstbg}{RGB}{204,236,204}  %
\definecolor{secondbg}{RGB}{255,224,178} %
\newcommand{\first}[1]{\cellcolor{firstbg}\textbf{#1}}
\newcommand{\second}[1]{\cellcolor{secondbg}#1}
\usepackage[pagebackref,breaklinks,colorlinks,allcolors=cvprblue]{hyperref}

\colorlet{headbg}{black!6}        %
\colorlet{betterc}{green!45!black}
\colorlet{worsec}{red!70!black}
\newcommand{\para}[1]{\noindent\textbf{#1}} %
\newcommand{\dneg}[1]{\textsubscript{\textcolor{worsec}{$-$#1}}}

\usepackage[most]{tcolorbox}
\tcolorboxenvironment{proposition}{enhanced,breakable,colback=cvprblue!6,colframe=cvprblue,
  boxrule=0pt,leftrule=1.5pt,sharp corners,left=4pt,right=4pt,top=2pt,bottom=2pt,
  before skip=6pt,after skip=6pt}

\newcommand*\circled[1]{\tikz[baseline=(char.base)]{
    \node[shape=circle,fill=black,text=white,inner sep=1pt] (char) {#1};}}

\newcommand{\yaqi}[1]{}  %
\def\confName{CVPR}
\def\confYear{2027}

\title{\method: Too Much of Hidden ``Smoothness'' in AI-Generated Videos}

\author{
Jianchong Chen$^{1}$\quad
Debottam Dutta$^{1}$\quad
Xinzhuo Li$^{1}$\\
Yongwei Wang$^{2}$\quad
Yaqi Xie$^{1}$\quad
Romit Roy Choudhury$^{1}$\\[0.5em]
$^{1}$University of Illinois Urbana-Champaign\qquad
$^{2}$Zhejiang University
}

\begin{document}
\maketitle

\begin{abstract}

We aim to detect AI-generated videos without assuming knowledge about the generative model that generated the video. Existing approaches typically use global representations for each video-frame and look for patterns in their temporal evolution. Understandably, global representations lose local structural variations, causing detectors to collapse many fine-grained temporal changes into coarse-grained motion. Our idea is to factor out coarse-grained motion and focus on how the relationships between local/neighboring image patches warp between consecutive frames. We call this ``residual'' motion and find that its distribution over the local neighborhoods diverges slowly, smoothly, in AI-generated videos. In comparison, real videos are far less smooth along that same residual divergence metric, offering an imperceptible signature to separate real from fake. Exactly why an AI model learns this smoothness is difficult to tell; we speculate that generative models tend to under-estimate the independence in motion dynamics among real-world objects. We evaluate our proposed detector, \ul{Local Evolution of Neighborhood Structures (LENS)}, across $4$ benchmarks covering $37$ generator subsets. Extensive evaluation shows that LENS achieves an average AUC of $87.3$\%, outperforming the strongest SOTA training-free baseline by $12.8$\%.
Project page: \url{https://asdad123143214.github.io/lens/}

\end{abstract}

\section{Introduction}
Diffusion~\cite{dhariwal2021diffusionmodelsbeatgans,rombach2022highresolutionimagesynthesislatent, esser2024scalingrectifiedflowtransformers, ho2022imagenvideohighdefinition,ho2020denoisingdiffusionprobabilisticmodels} and flow-matching models~\cite{lipman2023flowmatchinggenerativemodeling,liu2022flowstraightfastlearning} are increasingly generating realistic videos, making it difficult to tell them apart from real ones.
The risks are immense, ranging from organized spread of misinformation across society, to playful misuse that can have unintended but far-reaching consequences for individuals.
It is crucial to continuously improve tools that the public can use to reliably detect AI-generated content.

Ideally, tools for detecting AI-generated content must generalize to unseen AI models; this remains challenging.
Supervised methods learn to distinguish using large labeled datasets~\cite{jimaging9100199,vahdati2024beyond,ma2024decof,chen2024demamba,song2024mmdet,kundu2025unite,shum2025detecting,li2026vina}, but their performance often degrades on generators not represented during training~\cite{epstein2023onlinedetectionaigeneratedimages}.
As new generators continue to emerge, maintaining broad coverage requires repeated dataset updates and detector retraining.
These limitations have motivated training-free approaches that exploit cues from pretrained models, or predefined statistics, without fitting a detector to labeled real and generated examples~\cite{choi_hfi_2026,choi_training-free_2025,brokman_manifold_2025,he_rigid_2024,leonardis_zero-shot_2025,sonoda_efficient_2026,betser_general_2025,ricker2024aerobladetrainingfreedetectionlatent}.

Training-free detectors \cite{zheng2025d3trainingfreeaigeneratedvideo,hayun2026trainingfreedetectiongeneratedvideos,brokman2026training} typically center around the temporal evolution of video frames.
Each frame is compressed into a global feature vector and detectors measure the vector's change-patterns across time.
Michels et al.~\cite{michels2026dataset} show that existing training-free detectors develop their decision boundaries largely based on these global motion-summaries.
While global summaries have been effective in the past, they average out local information that could hold robust clues about the source of the video.
This paper aims to look closer into the evolution of local structures inside video frames, and use them to boost detection accuracy.

Two central ideas underpin our proposed {\method} detector.
First, we break down a video frame in the granularity of local neighborhoods, and factor out any coarse motion of this neighborhood.
This means that if a bird in the video flies from location $l_1$ to $l_1+\Delta$, we discount this motion since we expect the generative model to have learnt this well.
Instead, we track how the local neighborhood around the bird's body---say the head, beak, wings, tails, and clouds---gets relatively warped across the consecutive frames.
We call this motion-discounted warping the ``residual motion'', and compute its distribution over all local neighborhoods inside a video frame.

Assuming $K$ local neighborhoods in a frame, we have K residuals for each time $t, t+1$ and so on.
We do not compare the residuals per-neighborhood since that would again amplify the effect of motion (detailed later).
Instead, our second idea is to compare the residual distributions across consecutive time frames, which can be correctly captured through a Wasserstein distance.
Intuitively, we want to probe a model's ability to vary the residual distribution.
Our suspicion is that models have still not learnt the complete motion dynamics (or physics) of the real-world, hence they inject less independence between various local components in a video.
We expect this to manifest through low divergence in the residual distributions, i.e., a level of excessive smoothness in the Wasserstein distance.

We evaluate \method{} on four recent and challenging benchmarks~\cite{ma2026onestopsolutionaigeneratedvideo,chen2024demamba,liu2024evalcrafterbenchmarkingevaluatinglarge,bansal2025videophy2challengingactioncentricphysical}, where it achieves state-of-the-art performance among existing training-free AI-generated video detectors. Our contributions are:
\begin{itemize}
\item Bringing a new lens to analyze the realness of videos. While prior work relied on inter-frame motion patterns, we discount motion and examine the statistics of local structural relationships, and their distributional changes through time.
\item Demonstrating through extensive empirical results that AI-generated videos can be detected with significantly more accuracy compared to SOTA detectors.
Our ongoing work is focused on using this result as a guidance to uncover deficiencies in generative models.

\end{itemize}

\section{Related work}
\subsection{Generative Models}

Image generation has progressed from GANs~\cite{goodfellow2014generativeadversarialnetworks,reed2016generativeadversarialtextimage} to diffusion~\cite{ho2020denoisingdiffusionprobabilisticmodels} and flow-matching models~\cite{lipman2023flowmatchinggenerativemodeling}, with Transformers replacing the convolutional U-Net~\cite{peebles2023scalablediffusionmodelstransformers}. Video generation followed the same path: autoregressive models generate discrete video tokens~\cite{kondratyuk2024videopoetlargelanguagemodel}, early diffusion models extend the 2D U-Net with temporal attention~\cite{ho2022videodiffusionmodels}, and current generators denoise the latents of a causal 3D VAE with a Diffusion Transformer~\cite{yang2025cogvideoxtexttovideodiffusionmodels,kong2025hunyuanvideosystematicframeworklarge,wan2025wan,agarwal2025cosmos}. In these models, the same weights are applied at every position and time step.

\subsection{AI Generated Content Detection}
\para{AI-generated image detection.} Early works on detecting AI-generated images relied on supervised learning, training CNN-based networks \cite{wang2020cnngeneratedimagessurprisinglyeasy,nataraj2019detectinggangeneratedfake} to distinguish real from AI-generated images. Later studies further improve these methods by exploiting the special traces left by generators, including spatial statistics and pixel co-occurrence patterns \cite{nataraj2019detectinggangeneratedfake}, frequency-domain artifacts \cite{frank2020leveragingfrequencyanalysisdeep,durall2020watchupconvolutioncnnbased,choi_hfi_2026} and reconstruction-based cues, which compare the input image with its reconstruction from a pretrained diffusion model or the autoencoder of a latent diffusion model \cite{wang2023dirediffusiongeneratedimagedetection,ricker2024aerobladetrainingfreedetectionlatent}. However, the main limitation of image detection methods is that they lack temporal information, which limits their capability on videos.

\para{AI-generated video detection.} Video forensics first targeted face manipulation and has since turned to fully generated scenes~\cite{kundu2025unite}. Supervised detectors learn spatio-temporal artifacts with video backbones or dedicated temporal modules~\cite{chen2024demamba,vahdati2024beyond,ma2024decof,song2024mmdet,kundu2025unite}, supported by large benchmarks~\cite{chen2024demamba,ma2026onestopsolutionaigeneratedvideo,liu2024evalcrafterbenchmarkingevaluatinglarge}, and multimodal LLMs reason about temporal and physical inconsistencies as agents~\cite{liu2025lavidagenticlvlmframework} or after fine-tuning~\cite{wen2026busterxmllmpoweredaigeneratedvideo,park2026vidguardr1aigeneratedvideodetection}. Training-free video detectors instead compute statistics of frame-level representations over time: D3 uses second-order temporal differences of frame features~\cite{zheng2025d3trainingfreeaigeneratedvideo}, STALL evaluates spatial and temporal likelihoods of frame embeddings under statistics calibrated on real videos~\cite{hayun2026trainingfreedetectiongeneratedvideos}, and Over-Coherence measures the excessive temporal coherence of generated videos~\cite{brokman2026training}. Michels et al.~\cite{michels2026dataset} show that some detectors built on such global temporal cues largely exploit dataset biases, i.e., generated videos move less than real ones. \method{} instead compares local structure before aggregating and removes the change caused only by content moving across the frame.

\begin{figure*}[!t]
    \centering
    \includegraphics[width=\textwidth]{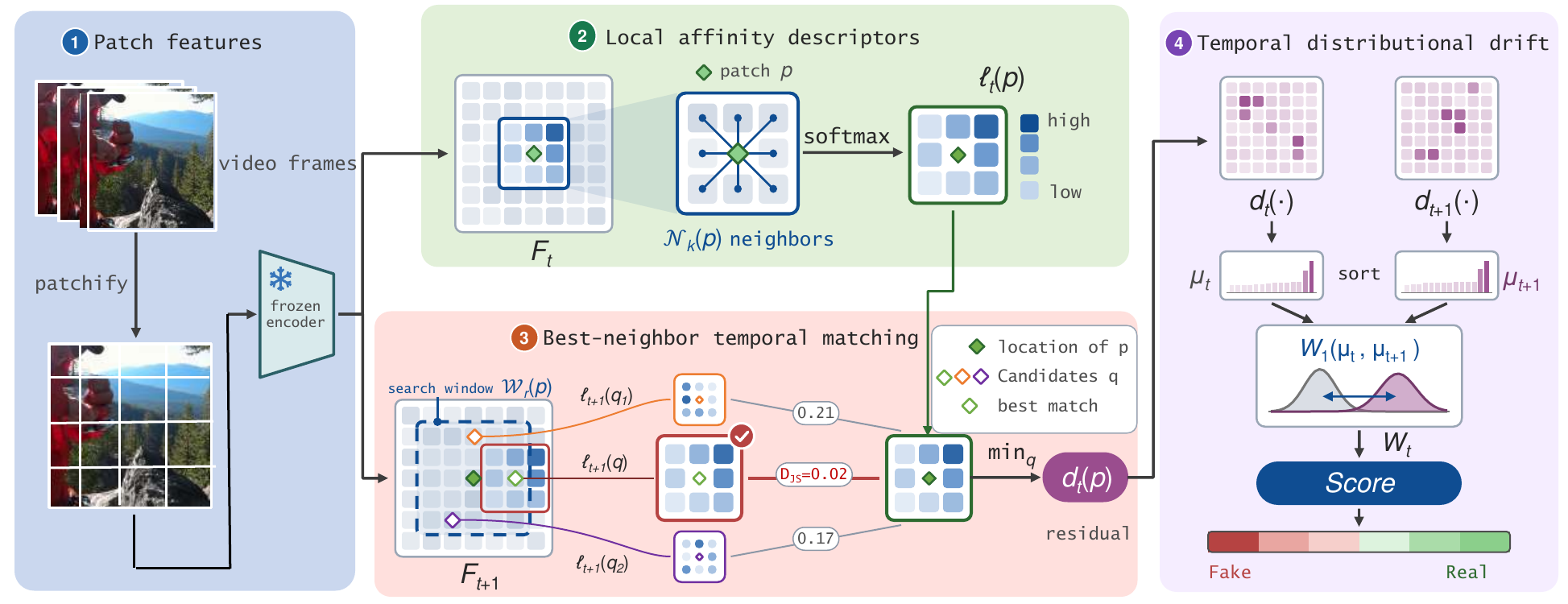}
    \caption{Overview of \method: \protect\circled{1} A pretrained encoder computes the representation for each patch in video frames. \protect\circled{2} Affinity between a patch and neighboring patches produces a local patch descriptor (a discrete distribution). \protect\circled{3} Warping of this local patch descriptor is measured in a larger $\mathcal{W}_r(p)$ neighborhood; the patch's motion is discounted. The minimal warp, in terms of Jensen-Shannon divergence is the per-patch residual. \protect\circled{4} Residual distributions over patches describe a global frame descriptor. The global descriptors are sorted and a Wasserstein distance $W_t$ is computed between adjacent frames. The mean $W_t$ is the final video score (low for fake videos).}
    \vspace{-0.1in}
    \label{fig:pipeline}
\end{figure*}

\section{LENS: The Method}
We aim to design a framework that measures the variability in the temporal evolution of local neighborhood warping.
We intend to leverage the strength of recent work on global feature evolution while retaining the finer-granularity of local information.
We first discuss how we hierarchically build global frame-level descriptors by extracting and aggregating features from a neighborhood of local patch-level descriptors.
Then we show how the temporal evolution of these descriptors can be captured through a sequence of divergence of global statistics over time.
We show evidence on how this variability-measure differs between real and generated videos, and we end with summarizing this variability to a video-level score, allowing us to separate AI-generated videos from real ones.

\subsection{Setup}
We represent a video $X \in \mathbb{R}^{3 \times T \times H \times W}$ as an ordered frame sequence $X = (I_1, \ldots, I_T)$ and call the frame pair $(I_t,I_{t+1})$ \emph{transition} $t$.
We use a frozen dense encoder $\Phi$ that maps each frame to features on a patch grid $\Omega$:
\begin{equation}
    \Phi(I_t)=F_t=\{f_t(p)\in\mathbb{R}^{C}:p\in\Omega\},
    \label{eq:encode}
\end{equation}
where $p$ is a patch location and $C$ is the feature dimension.

\subsection{Building Hierarchical Frame Descriptors}

$\blacksquare$ \textbf{Local Descriptors from Neighborhood Warping.}
For each patch location $p \in \Omega$, let $\mathcal{N}_k(p)$ be its local spatial neighborhood of scale $k$\footnote{$k$=$3$ implies a neighborhood of $3 \times 3$ patches with patch $p$ at its center.}.
Instead of treating $f_t(p)$ as an independent descriptor, {\method} focuses on the relationship between the patch $p$ and its neighbors $q \in \mathcal{N}_k(p)$.
Following the established affinity descriptor from~\cite{4270223}, we compute the normalized affinity between $p$ and $q$ as:
\begin{equation}
    \ell_t(p,q) = \frac{\exp{(a_t(p,q))}}{\sum_{q' \in \mathcal{N}_k(p)}\exp{(a_t(p,q'))}}, \quad q\in \mathcal{N}_k(p).
    \label{similar}
\end{equation}
where $a_t(p,q) = \frac{\langle f_t(p), f_t(q) \rangle}{\tau}$ is the affinity computed on the frozen foundation-model tokens.
Thus, $\ell_t(p)$ is also a discrete probability distribution (PMF) (see Fig. \ref{fig:pipeline}.\circled{2}), and the temperature $\tau >0$ controls the sharpness of this local affinity distribution.
Also, $\mathcal{N}_k(p)$ is the $k\times k$ window centered at $p$, excluding $p$ itself to avoid self-affinity.

Treating $\ell_t(p)$ as a relational patch descriptor, we now intend to capture how these local neighborhood relations warp over time.
Since $\ell_t(p)$ is a PMF, we can use a divergence measure to capture the warping between two consecutive frames.
In the interest of symmetry and boundedness, we use the Jensen-Shannon divergence~\cite{1991ITIT...37..145L} defined as:
\begin{equation}
\begin{split}
    D_{\mathrm{JS}}(u,v)&=
    \frac{1}{2}D_{\mathrm{KL}}(u\|m)+
    \frac{1}{2}D_{\mathrm{KL}}(v\|m),\\
\end{split}
\label{eq:js}
\end{equation}
where  $m=\frac{1}{2}(u+v)$. However, motion will likely displace local structures between frames, so the descriptor at $p$ in frame $t$ need not reappear at $p$ in the next frame.
To discount such expected displacement, we calculate the {\em residual} $d_t(p)$ over a local search window $\mathcal{W}_r(p)$ in frame $t+1$:
\begin{equation}
    d_t(p)=\min_{q\in\mathcal{W}_r(p)}
    D_{\mathrm{JS}}\bigl(\ell_t(p),\ell_{t+1}(q)\bigr).
    \label{eq:best-match}
\end{equation}

\begin{figure*}[!t]
    \centering
    \includegraphics[width=1\textwidth]{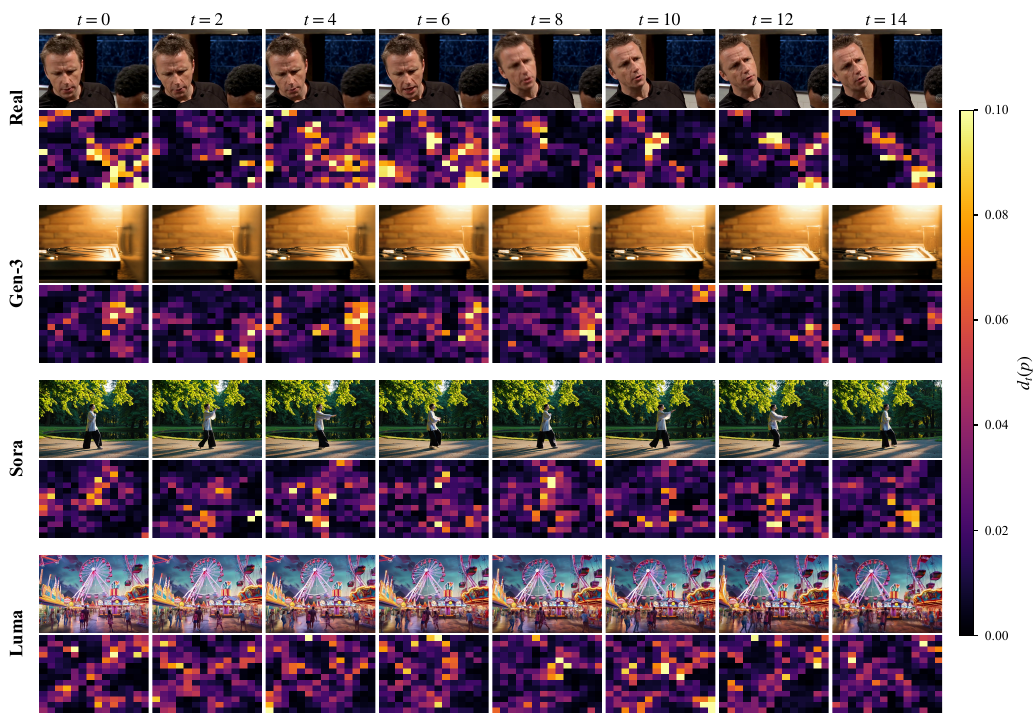}
    \caption{Per-patch residuals $d_t(p)$ of a real video and three generated videos (Gen-3, Sora, Luma) at frames $t=0,2,\dots,14$. All $4$ videos have very similar optical-flow scores, implying they have a similar degree of motion. The upper row of each video shows the frames and the lower row shows the residual of each patch (black is zero, values above $0.10$ are clipped). Notably, the residuals are concentrated in a few patches in each frame; a global representation of the frame would have averaged out these few local changes. Finally, these residuals are similar between real and generated videos, so by themselves, they are not adequate to detect AI-generated content.}
    \vspace{-0.1in}
    \label{fig:qualitive_heatmaps}
\end{figure*}

Essentially, residual $d_t(p)$ measures how much patch $p$'s local structure has warped (regardless of where it moved to within $\mathcal{W}_r(p)$).
Fig.~\ref{fig:qualitive_heatmaps} visualizes these residuals: in each frame pair, the residual changes are concentrated in a few (yellow-ish) patches.
A global representation of the frame would have averaged out these few local changes, forcing detectors to over-index on global inter-frame motion.
In contrast, {\method} is focusing on local, motion-discounted, neighborhood warping effects.
\\

\noindent$\blacksquare$ \textbf{Global Descriptors from Local Residuals.}
Local residual values do not convey how the frame changes \emph{as a
whole} from one transition to the next, so \method{} also builds a
\emph{global} descriptor of each transition.
This descriptor should not be driven by pure motion, so instead of comparing residuals per-neighborhood, we resort to a distributional representation as a global descriptor of the frame.
The empirical distribution of the local residuals is:
\begin{equation}
    \mu_t=\frac{1}{n}\sum_{p\in\Omega}\delta_{d_t(p)},\qquad n=|\Omega|.
    \label{eq:residual-set}
\end{equation}
where $\delta$ denotes the delta function.
Thus $\mu_t$ is essentially a discrete PMF, defined on residuals, for the whole frame at time $t$.
{\method} will use this as a global frame-descriptor, shown in Fig.~\ref{fig:pipeline}.\circled{4}.

\subsection{Evolution of the Global Descriptor}
We aim to track the frame-level global descriptor, i.e., how the residual statistics diverge between frames.
We employ the Wasserstein-1 distance between consecutive transitions,
$W_t=W_1(\mu_t,\mu_{t+1})$~\cite{peyré2020computationaloptimaltransport,bobkov2019onedimensional} which captures
the smallest average change of the residuals when the patches of transition
$t$ are paired with those of transition $t+1$ in any way.
This can be efficiently computed by {\em sorting} $\mu_t$ (see details in Appendix~\ref{supp:theory}) and applying $W_1(.,.)$ on the sorted values as follows:
\begin{equation}
    W_t=\frac{1}{n}\sum_{m=1}^{n}\left|D_t^{(m)}-D_{t+1}^{(m)}\right|,
    \label{eq:wasserstein}
\end{equation}
where $D_t^{(m)}$ is the $m$-th smallest value in $\{d_t(p)\}_{p\in\Omega}$.
In other words, we sort the two sets of local changes and average the absolute
differences between the sorted values.\\

\noindent$\blacksquare$ \textbf{Does $W_t$ contain motion?}
The sorting operation (prior to computing $W_t$) serves an important purpose: it factors out the motion of video objects.
To see this, consider the unsorted alternative to $W_t$ as follows:
\begin{equation}
    U_t=\frac{1}{n}\sum_{p\in\Omega}\bigl|d_t(p)-d_{t+1}(p)\bigr|.
    \label{eq:per-location}
\end{equation}
Here, $U_t$ compares residuals for the patch at the same position $p$ across time.
When content in a patch $p$ moves by $v$, $d_{t+1}(p)$ describes what was at $(p-v)$ in frame $t$, so to the first order,
motion rearranges the residuals across locations.
Thus, comparing for the same patch causes $U_t$ to over-index on motion as follows:
\begin{equation}
    U_t=W_t+R_t,\qquad R_t\ge 0,
    \label{eq:u-decomp}
\end{equation}
where $R_t$ is the change explained by rearrangement alone, which $W_t$ discards (proof in Appendix~\ref{supp:u-decomp}).
As an example, if the car in the video moves from patch $p_1$ to $p_2$ in one time step, and nothing else changes, $W_t$ remains $0$, whereas $U_t>0$ although the object itself is unchanged.
Existing detectors \cite{michels2026dataset} lean on metrics like $U_t$ and get ``distracted'' by the video's motion, as opposed to the underlying dynamics of video generation.
{\method} factors out the effect of this coarse object motion.

\begin{figure*}[!t]
    \centering
    \includegraphics[width=0.75\textwidth]{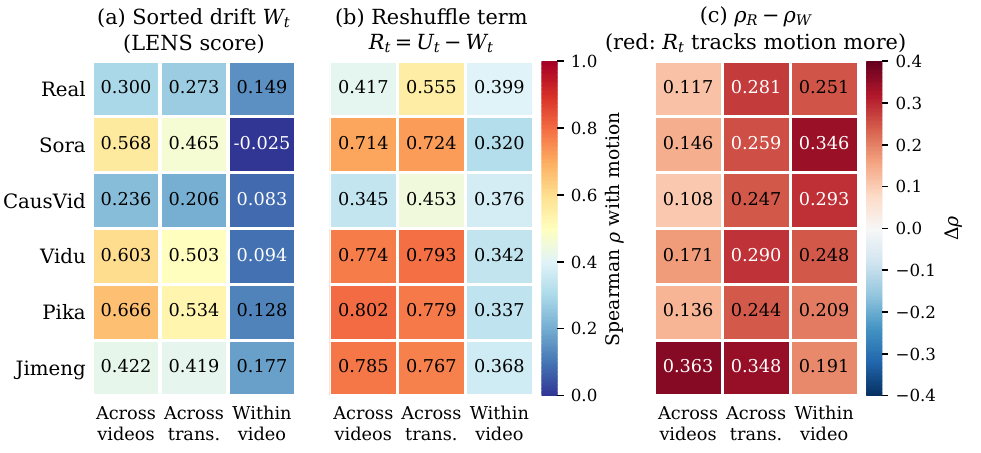}
    \vspace{-0.1in}
    \caption{Each cell is the Spearman correlation $\rho$ between how much the video moves (measured by mean SEA-RAFT~\cite{wang2024searaft} flow magnitude) and (a) the drift $W_t$ used by {\method}, or (b) the part $R_t=U_t-W_t$ that the per-location difference $U_t$ adds to $W_t$. A higher $\rho$ means the quantity is driven more by motion.
    \emph{Across videos}: average the scores($U_t, W_t$) and motion over time in each video, then correlate the videos from the same generators.
    \emph{Across trans.}: pool every transition of every video and correlate once.
    \emph{Within video}: correlate over time inside each video, then average over videos.
    (c)~$\rho_R-\rho_W$; darker red implies $R_t$ follows motion proportionally more than $W_t$.}
    \vspace{-0.1in}
    \label{fig:shuffle-motion}
\end{figure*}

Fig.~\ref{fig:shuffle-motion} verifies this on real data.
We use optical-flow as a measure of mobility (the mean optical-flow magnitude for each transition) and correlate against $W_t$ and $R_t$.
Notably, in every setting, $W_t$ (in Fig. \ref{fig:shuffle-motion}(a)) correlates much less strongly than the discarded term $R_t$ (in Fig. \ref{fig:shuffle-motion}(b)).
Further, within a video, $W_t$ barely tracks motion ($\rho$ between $-0.03$ and $0.18$).
Thus, scoring with $W_t$ instead of $U_t$ removes the motion-driven component, and {\method}'s score does not increase simply because video-objects are moving faster.

\subsection{Final Video Score}
\begin{figure}[!t]
    \centering
    \includegraphics[width=0.75\columnwidth]{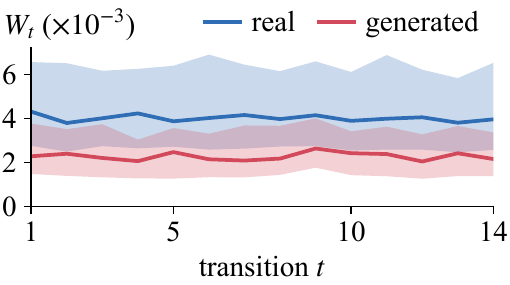}
    \vspace{-0.1in}
    \caption{$W_t$ at each transition for real (blue) and generated (red)
videos, motion-matched. Dark lines denote median.}
    \vspace{-0.1in}
    \label{fig:sorted-dist}
\end{figure}

Fig.~\ref{fig:sorted-dist} plots $W_t$ against time for many real and AI-generated videos.
Evidently, the blue curves from real videos cluster out at substantively higher values, compared to the red curves from AI-generated videos.
This implies fake videos exhibit smaller change in residual distributions, a type of ``smoothness'' in the $W_t$ divergence metric.
In contrast, real videos are choppy along the $W_t$ metric, but that choppiness is imperceptible since it is not along the patch-level motion dimensions.
Thus, capitalizing on the blue-red separation in Fig.~\ref{fig:sorted-dist}, we propose a video-level score that computes the mean over $W_t$ as:
\begin{equation}
    S_{\method}(X)=\frac{1}{T-2}\sum_{t=1}^{T-2}W_t .
    \label{eq:lens-score}
\end{equation}
We use $S_{\method}(X)$ as the detection score, with lower values indicating AI-generated videos.
\vspace{0.05in}

\noindent$\blacksquare$ \textbf{Why are AI-generated videos ``smoother''?} \\
It is difficult to answer this question given that LENS generalizes across diffusion, flow, and auto-regressive models.
Our best guess is that generative models learn space-time correlations that best explain their training data, and the learnt correlation under-estimates the true independence in real-world motion.
A tree-leaf and a nearby person move independently, but this disentangled motion dynamics may not be easy to learn.
This might explain why the (ordered) residual distribution between frames varies smoothly in AI-generated videos, meaning that when object A is made to move suddenly, the model must compensate by reducing variation in object B's movement.
With real videos, there are no such constraints, and objects move as per the laws of nature/physics, some correlated, and others independent.

\section{Experiments}

\noindent $\blacksquare$\ \textbf{Datasets.} We evaluate on four benchmarks that together
cover 37 generators.
\textit{GenVideo}~\cite{chen2024demamba}:
ModelScope~\cite{wang2023modelscope}, MorphStudio~\cite{morphstudio2023},
MoonValley~\cite{moonvalley2024}, HotShot~\cite{hotshot2023},
Show-1~\cite{zhang2025show1}, Gen-2~\cite{esser2023structure},
Crafter~\cite{chen2024videocrafter1}, LaVie~\cite{wang2025lavie},
WildScrape~\cite{chen2024demamba} and Sora~\cite{brooks2024sora}.
\textit{AIGVDBench}~\cite{ma2026onestopsolutionaigeneratedvideo}, closed-source
subset: Sora, Kling~\cite{kuaishou2024kling}, Gen-2, Gen-3~\cite{runway2024gen3},
CausVid~\cite{yin2025causvid}, Luma~\cite{luma2024dreammachine},
Pika~\cite{pikalabs2023pika}, Open-Sora~\cite{zheng2024opensora},
Jimeng~\cite{bytedance2024jimeng} and Vidu~\cite{bao2024vidu}.
\textit{VideoPhy-2}~\cite{bansal2025videophy2challengingactioncentricphysical}:
CogVideoX-5B~\cite{yang2025cogvideoxtexttovideodiffusionmodels},
VideoCrafter2~\cite{chen2024videocrafter2overcomingdatalimitations},
HunyuanVideo~\cite{kong2025hunyuanvideosystematicframeworklarge},
Cosmos~\cite{agarwal2025cosmos}, Wan2.1-14B~\cite{wan2025wan}, Sora and Luma
Ray2~\cite{lumaai2025ray2}.
\textit{EvalCrafter}~\cite{liu2024evalcrafterbenchmarkingevaluatinglarge}: ten
subsets from Pika\cite{pikalabs2023pika}, MoonValley\cite{moonvalley2024}, Gen-2\cite{esser2023structure}, HotShot\cite{hotshot2023}, LaVie\cite{wang2025lavie}, ModelScope\cite{wang2023modelscope} and Floor33\cite{liu2024evalcrafterbenchmarkingevaluatinglarge},
including two release versions of Gen-2 and Pika. Each generator subset is paired with an
equal number of real videos, so every evaluation set is balanced.
\textit{GenVideo} ($\sim$8.6k fake videos) and the closed-source subset of
\textit{AIGVDBench} ($\sim$20k fake videos) are paired with real videos from their own test
sets. \textit{EvalCrafter} ($\sim$7k fake videos) and \textit{VideoPhy-2} ($\sim$6.8k fake videos) contain
only generated videos; we pair them with MSR-VTT~\cite{xu2016msrvtt}.

\begin{table*}[!t]
\centering
\caption{Comparison with training-free detectors, averaged over the generators of each benchmark (macro AUC and AP, \%). Generated videos are the positive class; image detectors score every frame and average the scores over frames. In each row and metric, the best result is in bold on a green background and the second best is on an orange background.}
\label{tab:video-macro-results}
\footnotesize
\setlength{\tabcolsep}{1.5pt}
\resizebox{\textwidth}{!}{%
\begin{tabular}{lw{c}{2.8em}w{c}{2.8em}w{c}{2.8em}w{c}{2.8em}w{c}{2.8em}w{c}{2.8em}w{c}{2.8em}w{c}{2.8em}w{c}{2.8em}w{c}{2.8em}w{c}{2.8em}w{c}{2.8em}w{c}{2.8em}w{c}{2.8em}w{c}{2.8em}w{c}{2.8em}w{c}{2.8em}w{c}{2.8em}}
\toprule
\multirow{3}{*}{Benchmark}
& \multicolumn{8}{c}{Image detectors} & \multicolumn{10}{c}{Video detectors} \\
\cmidrule(lr){2-9}\cmidrule(lr){10-19}
& \multicolumn{2}{c}{RIGID} & \multicolumn{2}{c}{ZED} & \multicolumn{2}{c}{HFI} & \multicolumn{2}{c}{AEROBLADE} & \multicolumn{2}{c}{D3-L2} & \multicolumn{2}{c}{D3-cos} & \multicolumn{2}{c}{STALL} & \multicolumn{2}{c}{Over-Coherence} & \multicolumn{2}{c}{\method{}} \\
\cmidrule(lr){2-3}\cmidrule(lr){4-5}\cmidrule(lr){6-7}\cmidrule(lr){8-9}\cmidrule(lr){10-11}\cmidrule(lr){12-13}\cmidrule(lr){14-15}\cmidrule(lr){16-17}\cmidrule(lr){18-19}
& AUC & AP & AUC & AP & AUC & AP & AUC & AP & AUC & AP & AUC & AP & AUC & AP & AUC & AP & AUC & AP \\
\midrule
AIGVDBench & 56.5 & 58.4 & 35.4 & 42.5 & 59.9 & 59.6 & 59.3 & 58.7 & 67.6 & 68.5 & 69.4 & 70.4 & \second{77.2} & \second{76.9} & 68.9 & 67.8 & \first{85.8} & \first{85.8} \\
EvalCrafter & 59.7 & 60.7 & 70.9 & 68.1 & 25.9 & 39.3 & 28.4 & 40.2 & 81.2 & 76.3 & 81.4 & 74.9 & \second{83.7} & \second{81.8} & 65.1 & 55.4 & \first{90.7} & \first{86.7} \\
GenVideo & 61.4 & 62.5 & 65.5 & 64.7 & 21.4 & 37.3 & 22.4 & 37.9 & 79.2 & 79.1 & \second{80.5} & \second{79.4} & 78.1 & 78.4 & 61.3 & 52.3 & \first{88.6} & \first{85.2} \\
VideoPhy-2 & 63.5 & 62.9 & \second{69.1} & \second{67.0} & 25.7 & 38.7 & 26.2 & 37.8 & 66.3 & 59.6 & 66.6 & 59.3 & 54.1 & 52.4 & 57.1 & 49.2 & \first{84.3} & \first{77.4} \\
\midrule
Average & 60.3 & 61.1 & 60.2 & 60.6 & 33.2 & 43.7 & 34.1 & 43.7 & 73.6 & 70.9 & \second{74.5} & 71.0 & 73.3 & \second{72.4} & 63.1 & 56.2 & \first{87.3} & \first{83.8} \\
\bottomrule
\end{tabular}}
\end{table*}

\noindent $\blacksquare$\ \textbf{Metrics}
We report the Area Under the ROC Curve (AUC) and Average Precision (AP) per generator and as macro averages over the generators of each benchmark. AUC measures how well a detector ranks generated above real videos, and AP summarizes the precision--recall curve for the generated (positive) class.\\
\noindent $\blacksquare$\ \textbf{Baselines}
We compare \method{} with training-free detectors. Four are image detectors
applied frame by frame: RIGID~\cite{he_rigid_2024},
AEROBLADE~\cite{ricker2024aerobladetrainingfreedetectionlatent},
ZED~\cite{leonardis_zero-shot_2025} and HFI~\cite{choi_hfi_2026}. Three are
video detectors that track a global representation of each frame over time:
D3~\cite{zheng2025d3trainingfreeaigeneratedvideo}, with its L2 and cosine
variants, STALL~\cite{hayun2026trainingfreedetectiongeneratedvideos} and
Over-Coherence~\cite{brokman2026training}. \\
\noindent $\blacksquare$\ \textbf{Implementation Details}
\label{sec:impl}
We use the official code from RIGID~\cite{he_rigid_2024}, AEROBLADE~\cite{ricker2024aerobladetrainingfreedetectionlatent}, D3~\cite{zheng2025d3trainingfreeaigeneratedvideo}, STALL \cite{hayun2026trainingfreedetectiongeneratedvideos}, Over-Coherence~\cite{brokman2026training}, and reimplement ZED~\cite{leonardis_zero-shot_2025} and HFI~\cite{choi_hfi_2026} following their papers. Image detectors are applied to every frame, and we report the mean over all frames. By default, we take the first 2 seconds of each video at 8 fps, resized to $224\times224$. We use a $3\times3$ neighborhood without the center patch, a $5\times5$ search window, $\tau=0.1$, and DINOv3 ViT-L/16~\cite{siméoni2025dinov3} as the encoder, which yields a $14\times14$ patch grid. Motion in \cref{fig:shuffle-motion} is the mean SEA-RAFT~\cite{wang2024searaft} optical-flow magnitude per transition. More details in Appendix~\ref{supp:motion}.

\subsection{Main Results}

\begin{table*}[!t]
\centering
\caption{Per-generator AUC and AP (\%) on the four benchmarks. Layout and marking as in Table~\ref{tab:video-macro-results}.}
\label{tab:per-generator}
\footnotesize
\setlength{\tabcolsep}{1.5pt}
\renewcommand{\arraystretch}{0.92}
\resizebox{\textwidth}{!}{%
\begin{tabular}{lw{c}{2.8em}w{c}{2.8em}w{c}{2.8em}w{c}{2.8em}w{c}{2.8em}w{c}{2.8em}w{c}{2.8em}w{c}{2.8em}w{c}{2.8em}w{c}{2.8em}w{c}{2.8em}w{c}{2.8em}w{c}{2.8em}w{c}{2.8em}w{c}{2.8em}w{c}{2.8em}w{c}{2.8em}w{c}{2.8em}}
\toprule
\multirow{3}{*}{Generator}
& \multicolumn{8}{c}{Image detectors} & \multicolumn{10}{c}{Video detectors} \\
\cmidrule(lr){2-9}\cmidrule(lr){10-19}
& \multicolumn{2}{c}{RIGID} & \multicolumn{2}{c}{ZED} & \multicolumn{2}{c}{HFI} & \multicolumn{2}{c}{AEROBLADE} & \multicolumn{2}{c}{D3-L2} & \multicolumn{2}{c}{D3-cos} & \multicolumn{2}{c}{STALL} & \multicolumn{2}{c}{Over-Coherence} & \multicolumn{2}{c}{\method{}} \\
\cmidrule(lr){2-3}\cmidrule(lr){4-5}\cmidrule(lr){6-7}\cmidrule(lr){8-9}\cmidrule(lr){10-11}\cmidrule(lr){12-13}\cmidrule(lr){14-15}\cmidrule(lr){16-17}\cmidrule(lr){18-19}
& AUC & AP & AUC & AP & AUC & AP & AUC & AP & AUC & AP & AUC & AP & AUC & AP & AUC & AP & AUC & AP \\
\midrule
\multicolumn{19}{l}{\textit{AIGVDBench}} \\
CausVid & \first{85.9} & \first{85.5} & 13.0 & 32.6 & 52.6 & 48.2 & 60.5 & 57.5 & 65.0 & 61.0 & 64.5 & 59.7 & \second{80.5} & \second{81.7} & 58.9 & 52.0 & 75.9 & 70.6 \\
Gen-2 & 55.5 & 56.1 & 28.0 & 36.9 & 55.3 & 54.8 & 56.9 & 54.7 & 84.5 & 86.0 & 88.6 & \second{89.4} & 85.6 & 85.0 & \second{90.2} & 86.5 & \first{97.6} & \first{97.6} \\
Gen-3 & 32.2 & 40.0 & 49.2 & 50.6 & 65.2 & 69.2 & 64.0 & 66.7 & 58.5 & 59.2 & 58.5 & 58.9 & \second{79.1} & \second{79.3} & 57.3 & 56.6 & \first{79.8} & \first{80.5} \\
Jimeng & 59.8 & 60.2 & 6.1 & 31.4 & 55.9 & 50.1 & 46.7 & 44.6 & 66.2 & 67.2 & 73.5 & 73.9 & 77.7 & 77.2 & \second{84.7} & \second{85.2} & \first{91.7} & \first{91.9} \\
Kling & 50.7 & 51.5 & 37.4 & 41.7 & 53.5 & 54.5 & 51.0 & 52.6 & 64.1 & 64.2 & 65.1 & 66.3 & \second{71.7} & \second{73.7} & 64.2 & 62.4 & \first{95.0} & \first{95.8} \\
Luma & 59.1 & 60.3 & 42.4 & 47.8 & 59.1 & 60.0 & 59.0 & 59.3 & 66.2 & 65.3 & 67.0 & 66.2 & \second{81.4} & \second{80.4} & 65.1 & 62.1 & \first{86.0} & \first{84.9} \\
Open-Sora & 66.0 & 66.2 & 47.3 & 48.1 & 72.7 & 71.3 & 68.4 & 66.2 & 74.9 & 78.7 & 78.1 & \second{81.7} & \second{82.2} & 81.3 & 80.1 & 81.4 & \first{86.6} & \first{88.5} \\
Pika & 32.1 & 39.6 & 61.4 & 56.1 & 85.4 & \second{86.4} & \second{86.7} & 85.6 & 73.5 & 76.5 & 76.0 & 79.2 & 79.7 & 79.8 & 72.7 & 73.1 & \first{89.7} & \first{90.8} \\
Sora & 59.3 & 60.3 & 30.7 & 38.5 & 54.2 & 52.8 & 52.3 & 50.8 & 60.5 & 62.3 & 59.9 & 63.0 & \second{74.7} & \second{72.7} & 53.8 & 53.9 & \first{77.9} & \first{78.5} \\
Vidu & 64.9 & 64.4 & 38.2 & 41.1 & 45.3 & 48.4 & 47.7 & 49.2 & 62.5 & 65.1 & 63.1 & 65.9 & \second{70.3} & \second{68.6} & 61.7 & 64.5 & \first{77.7} & \first{78.5} \\
\midrule
\multicolumn{19}{l}{\textit{EvalCrafter}} \\
MoonValley & 70.4 & 70.6 & 81.0 & 71.7 & 15.2 & 33.2 & 17.7 & 33.7 & 86.8 & \second{83.1} & \second{87.7} & 81.9 & 72.6 & 67.8 & 69.2 & 58.0 & \first{93.7} & \first{90.6} \\
Floor33 & 64.9 & 66.5 & 67.3 & 68.1 & 26.9 & 39.4 & 30.5 & 41.0 & 74.5 & 69.0 & 73.6 & 67.2 & \second{84.0} & \first{82.0} & 56.2 & 48.6 & \first{86.1} & \second{81.6} \\
Gen-2 & 57.0 & 54.5 & 63.3 & 58.5 & 43.3 & 47.3 & 43.5 & 47.0 & 88.7 & 83.0 & \second{89.3} & 82.3 & 88.4 & \second{86.0} & 70.3 & 57.4 & \first{94.1} & \first{89.0} \\
Gen-2 (Dec.) & 74.5 & 74.4 & 57.6 & 53.6 & 17.2 & 33.7 & 14.7 & 33.0 & 90.2 & 84.9 & \second{91.0} & 84.1 & 89.4 & \second{88.7} & 78.1 & 65.0 & \first{97.3} & \first{94.2} \\
HotShot & 45.5 & 48.3 & \first{87.6} & \first{87.6} & 12.2 & 33.6 & 11.8 & 33.5 & 74.6 & 68.1 & 73.5 & 64.5 & 78.5 & 77.1 & 50.9 & 45.3 & \second{85.2} & \second{78.9} \\
LaVie & 54.2 & 57.7 & 51.3 & 52.9 & 11.8 & 33.3 & 23.0 & 40.6 & 73.6 & 72.5 & 74.4 & 72.2 & \first{87.3} & \first{86.4} & 62.3 & 54.1 & \second{85.1} & \second{82.1} \\
LaVie-Interp. & 61.1 & 63.7 & 75.1 & 72.0 & 13.5 & 33.2 & 28.9 & 41.7 & 78.8 & 72.9 & 79.2 & 72.0 & \second{85.3} & \first{84.9} & 56.7 & 49.4 & \first{89.1} & \second{84.3} \\
ModelScope & 56.1 & 57.2 & 56.8 & 60.3 & 15.6 & 33.7 & 17.0 & 33.6 & 71.2 & 65.6 & 70.6 & 63.1 & \second{79.1} & \second{77.5} & 56.1 & 48.4 & \first{85.0} & \first{80.9} \\
Pika & 55.2 & 55.6 & 85.2 & 79.1 & 53.5 & 52.2 & 49.1 & 47.9 & 86.5 & 80.9 & \second{86.9} & 80.2 & 83.8 & \second{82.0} & 77.0 & 65.4 & \first{96.0} & \first{93.2} \\
Pika v1 (Dec.) & 58.3 & 58.1 & 83.4 & 77.5 & 49.4 & 53.0 & 47.6 & 49.6 & 87.2 & 82.8 & 87.8 & 81.7 & \second{88.2} & \second{86.2} & 74.6 & 62.2 & \first{95.1} & \first{91.9} \\
\midrule
\multicolumn{19}{l}{\textit{GenVideo}} \\
Crafter & 69.6 & 70.5 & 68.7 & 73.4 & 14.4 & 34.3 & 13.9 & 33.2 & 84.6 & 86.2 & \second{86.9} & \second{87.7} & 83.0 & 83.8 & 69.4 & 57.8 & \first{93.2} & \first{91.3} \\
Gen-2 & 64.8 & 64.5 & 61.1 & 56.2 & 31.8 & 40.8 & 28.8 & 38.9 & 91.6 & 91.5 & \second{93.7} & \second{92.7} & 85.6 & 87.3 & 74.1 & 61.2 & \first{96.3} & \first{93.4} \\
HotShot & 44.7 & 47.6 & \first{86.9} & \first{86.7} & 12.9 & 34.2 & 11.8 & 33.6 & 77.5 & 77.7 & 77.3 & 74.6 & 78.8 & 77.8 & 49.5 & 44.7 & \second{86.0} & \second{80.9} \\
LaVie & 56.7 & 59.6 & 63.6 & 63.2 & 13.6 & 33.6 & 25.9 & 41.2 & 77.9 & 78.6 & 79.5 & 79.7 & \second{83.3} & \second{82.8} & 61.6 & 52.9 & \first{87.8} & \first{84.7} \\
ModelScope & 55.4 & 56.7 & 56.8 & 59.5 & 17.0 & 34.2 & 16.9 & 33.6 & 72.8 & 72.4 & 72.1 & 70.2 & \second{75.6} & \second{75.7} & 54.5 & 47.6 & \first{85.7} & \first{82.3} \\
MoonValley & 69.7 & 70.4 & 79.5 & 69.8 & 16.8 & 33.5 & 17.4 & 33.6 & 90.0 & 90.7 & \second{92.1} & \second{91.6} & 72.0 & 75.5 & 71.2 & 59.4 & \first{94.2} & \first{91.7} \\
MorphStudio & 64.3 & 66.2 & 66.7 & 67.0 & 28.4 & 40.7 & 30.4 & 41.2 & 76.7 & 76.3 & 76.2 & 75.5 & \second{80.3} & \second{81.4} & 56.4 & 48.4 & \first{86.8} & \first{83.0} \\
Show-1 & 53.4 & 53.7 & 56.7 & 57.1 & 53.5 & 53.6 & 45.7 & 49.9 & 84.5 & \second{82.9} & \second{84.7} & 82.6 & 80.8 & 79.5 & 62.1 & 51.9 & \first{93.8} & \first{89.7} \\
Sora & \second{76.7} & \first{78.6} & 52.8 & 53.4 & 7.5 & 32.9 & 7.2 & 32.1 & 75.4 & 73.3 & 74.8 & 73.9 & 71.6 & 73.9 & 56.6 & 48.9 & \first{80.6} & \second{75.5} \\
WildScrape & 58.4 & 57.7 & 62.4 & 60.7 & 18.4 & 35.0 & 26.1 & 41.8 & 60.6 & 62.0 & 67.9 & 65.9 & \second{70.3} & \second{66.2} & 57.4 & 50.3 & \first{81.7} & \first{79.5} \\
\midrule
\multicolumn{19}{l}{\textit{VideoPhy-2}} \\
CogVideoX-5B & 48.8 & 49.7 & \second{80.5} & \second{78.9} & 38.5 & 44.0 & 37.4 & 43.3 & 68.5 & 64.3 & 69.2 & 64.5 & 55.5 & 56.3 & 62.8 & 53.2 & \first{87.8} & \first{81.8} \\
Cosmos & 68.0 & 65.9 & \second{74.2} & \second{70.0} & 31.8 & 38.8 & 22.5 & 34.9 & 69.5 & 61.5 & 67.7 & 59.1 & 46.5 & 50.1 & 55.5 & 47.6 & \first{86.1} & \first{77.6} \\
Luma Ray2 & 66.2 & 66.8 & \second{79.0} & \first{81.7} & 41.4 & 47.1 & 33.0 & 39.7 & 67.8 & 60.3 & 66.8 & 58.9 & 50.6 & 52.4 & 58.0 & 48.9 & \first{85.9} & \second{78.8} \\
HunyuanVideo & 55.6 & 55.8 & 62.3 & \second{61.7} & 15.1 & 33.5 & 34.7 & 41.5 & 63.6 & 56.9 & \second{66.1} & 58.7 & 49.0 & 50.9 & 57.7 & 49.3 & \first{76.2} & \first{68.5} \\
Sora & \second{82.0} & \second{80.4} & 48.8 & 49.0 & 12.2 & 33.1 & 11.4 & 32.9 & 68.9 & 63.0 & 69.9 & 62.5 & 64.7 & 62.8 & 53.4 & 46.9 & \first{90.9} & \first{86.0} \\
VideoCrafter2 & 58.1 & 56.9 & \second{75.1} & \first{70.8} & 4.2 & 31.7 & 10.9 & 32.1 & 59.1 & 52.2 & 58.8 & 51.5 & 65.7 & \second{70.4} & 47.3 & 43.7 & \first{76.5} & 68.4 \\
Wan2.1 & 65.8 & \second{64.7} & 63.8 & 56.9 & 36.8 & 42.5 & 34.0 & 40.5 & 66.4 & 59.0 & \second{67.6} & 59.8 & 53.7 & 56.0 & 65.3 & 55.0 & \first{86.8} & \first{80.8} \\
\bottomrule
\end{tabular}}
\end{table*}

We start with our main results in
Table~\ref{tab:video-macro-results} and Table~\ref{tab:per-generator}. Table~\ref{tab:video-macro-results} summarizes the benchmark-level macro AP/AUC values for all the training-free methods and \method{} outperforms all the baselines by a large margin on all benchmarks, with an average AUC of 87.3\% and AP of 83.8\% across the four benchmarks. Comparing with the second-best method, \method{} attains a 17.2\% relative improvement in AUC against D3-cos and 15.7\% against STALL in AP.

Table~\ref{tab:per-generator} provides the per-generator values on each benchmark. \method{} performs best on most generators and second best on few, namely, HotShot in EvalCrafter and GenVideo; LaVie in EvalCrafter while losing out on CausVid in AIGVDBench.  HotShot is closer to an image model based on SDXL~\cite{sdxl}, and makes short GIFs of about 8 frames. This gives only about $7$ transitions to average the LENS score, which is usually not enough to capture the temporal evolution of residual statistics. Similarly, LaVie generates videos through a cascade of three models, where the base model creates only $16$ keyframes which are then passed through a temporal and spatial upsampler. Due to the low frame rate of the base model, the temporal evolution of $W_t$'s look choppy just like real videos, which makes it hard for LENS to separate them. But on the interpolated videos (LaVie-Interp.), \method{} is the best detector. Finally, CausVid~\cite{yin2025causvid} is an autoregressive generator distilled from a bidirectional diffusion model.
It generates a video chunk-by-chunk, each chunk conditioned on the previous ones.
This causes more temporal flicker across chunks, so its residual statistics vary along the video, making it harder for {\method} to distinguish. This suggests that jointly denoising all frames, as diffusion- and flow-based generators do, makes local neighborhood structures evolve more smoothly over time than in real videos, and \method{} exploits this smoothness as a signature of generated content. Generators that depart from such dense, joint generation, through very few frames, or a low base frame rate, may weaken this signature.

\subsection{Discussion and Ablations}
\label{sec:ablation}

\noindent $\blacksquare$\textbf{Importance of Distributional representation.}  We model $\mu_t$, a PMF over residuals, as frame-level global descriptor and use $W_t$ to capture the temporal evolution of the residual statistics. We put both these choices to test in this section, by comparing with two alternatives in Table~\ref{tab:abl-agg} -- (i) Mean level: using the mean residual level $\bar{d_t} = \frac{1}{|\Omega|} \sum_{p=1}^{|\Omega|}d_t(p)$ as a frame-level descriptor and using $s = \frac{1}{(T-1)}\sum_{t=1}^{T-1} \bar{d_t}$ as a detection score, and (ii) Unsorted $U_t$: using the per-location difference $U_t$ to capture the temporal evolution of the residual statistics. Mean level has the worst performance of the three suggesting why $d_t$, i.e. the local descriptor alone is not enough. $U_t$ improving over mean and falling behind $W_t$ validates our claim that, global descriptors are more powerful than local descriptors and are needed, however, a global descriptor like $U_t$, built on motion cues, introduces motion related noise into the detection score and thus hurts the overall performance.

\begin{table}[!t]
\centering
\caption{Components of \method{}. Aggregation of the same residuals. Mean level: the mean residual $\bar d$ over all patches and transitions. Subscripts: difference to Sorted $W_t$.}
\label{tab:abl-agg}
\scriptsize
\setlength{\tabcolsep}{1.2pt}
\renewcommand{\arraystretch}{1.1}
\resizebox{\columnwidth}{!}{%
\begin{tabular}{@{}l*{10}{c}@{}}
\toprule
 & \multicolumn{2}{c}{AIGVD} & \multicolumn{2}{c}{EvalC} & \multicolumn{2}{c}{GenV} & \multicolumn{2}{c}{VPhy2} & \multicolumn{2}{c}{Avg} \\
\cmidrule(lr){2-3}\cmidrule(lr){4-5}\cmidrule(lr){6-7}\cmidrule(lr){8-9}\cmidrule(lr){10-11}
Variant & AUC & AP & AUC & AP & AUC & AP & AUC & AP & AUC & AP \\
\midrule
Sorted $W_t$ (\method{}) & \first{85.6} & \first{86.0} & \first{90.5} & \first{87.1} & \first{88.9} & \first{86.0} & \first{85.0} & \first{78.3} & \first{87.5} & \first{84.4} \\
Unsorted $U_t$ & \second{82.8} & \second{84.8} & \second{81.4} & \second{76.8} & \second{77.5} & \second{73.5} & \second{68.7} & \second{62.5} & \second{77.6\dneg{9.9}} & \second{74.4\dneg{10.0}} \\
Mean level & 80.5 & 83.8 & 75.3 & 70.8 & 70.4 & 66.9 & 60.1 & 54.8 & 71.6\dneg{15.9} & 69.1\dneg{15.3} \\
\bottomrule
\end{tabular}}
\end{table}

\begin{table}[!t]
\centering

\caption{Encoders. All are ViT-L except SigLIP2 and X-CLIP (ViT-B/16). V-JEPA~2.1 is applied to each frame; X-CLIP takes groups of 8 frames as input, as in D3.}
\label{tab:abl-repr}
\scriptsize
\setlength{\tabcolsep}{1.2pt}
\renewcommand{\arraystretch}{1.1}
\scalebox{1.11}{%
\begin{tabular}{@{}l*{10}{c}@{}}
\toprule
 & \multicolumn{2}{c}{AIGVD} & \multicolumn{2}{c}{EvalC} & \multicolumn{2}{c}{GenV} & \multicolumn{2}{c}{VPhy2} & \multicolumn{2}{c}{Avg} \\
\cmidrule(lr){2-3}\cmidrule(lr){4-5}\cmidrule(lr){6-7}\cmidrule(lr){8-9}\cmidrule(lr){10-11}
Variant & AUC & AP & AUC & AP & AUC & AP & AUC & AP & AUC & AP \\
\midrule
DINOv3 \ (\method{}) & \first{85.6} & \first{86.0} & \first{90.5} & \first{87.1} & \first{88.9} & \first{86.0} & \first{85.0} & \first{78.3} & \first{87.5} & \first{84.4} \\
\midrule
V-JEPA~2.1 & \second{81.9} & \second{81.5} & \second{88.5} & \second{85.2} & \second{87.6} & \second{85.0} & 80.1 & 72.6 & \second{84.5} & \second{81.1} \\
DINOv2-reg & 78.0 & 78.6 & 86.9 & 81.7 & 85.8 & 81.1 & \second{81.3} & \second{73.0} & 83.0 & 78.6 \\
SigLIP2 & 74.6 & 74.3 & 84.2 & 80.6 & 83.8 & 80.8 & 77.8 & 71.2 & 80.1 & 76.7 \\
CLIP & 74.2 & 73.6 & 85.2 & 80.7 & 86.1 & 82.9 & 78.3 & 70.6 & 81.0 & 76.9 \\
X-CLIP & 78.2 & 78.1 & 85.4 & 80.1 & 84.7 & 79.6 & 77.7 & 69.4 & 81.5 & 76.8 \\
\bottomrule
\end{tabular}}
\end{table}

\begin{table}[!t]
\centering
\caption{Robustness of \method{} against common degradations.}
\label{tab:abl-robust}
\scriptsize
\setlength{\tabcolsep}{1.2pt}
\renewcommand{\arraystretch}{1.1}
\scalebox{1.11}{%
\begin{tabular}{@{}l*{10}{c}@{}}
\toprule
 & \multicolumn{2}{c}{AIGVD} & \multicolumn{2}{c}{EvalC} & \multicolumn{2}{c}{GenV} & \multicolumn{2}{c}{VPhy2} & \multicolumn{2}{c}{Avg} \\
\cmidrule(lr){2-3}\cmidrule(lr){4-5}\cmidrule(lr){6-7}\cmidrule(lr){8-9}\cmidrule(lr){10-11}
Variant & AUC & AP & AUC & AP & AUC & AP & AUC & AP & AUC & AP \\
\midrule
Clean (\method{}) & 85.6 & 86.0 & 90.5 & 87.1 & 88.9 & 86.0 & 85.0 & 78.3 & 87.5 & 84.4 \\
Crop 70\% area & 84.9 & 84.8 & 89.9 & 86.8 & 88.5 & 85.6 & 84.3 & 77.9 & 86.9 & 83.8 \\
Blur $\sigma{=}1$ & 85.9 & 86.2 & 90.6 & 87.3 & 88.8 & 86.2 & 85.2 & 78.6 & 87.6 & 84.6 \\
Noise $\sigma{=}2/255$ & 84.7 & 85.1 & 89.6 & 87.8 & 87.7 & 85.4 & 84.1 & 79.3 & 86.5 & 84.4 \\
Noise $\sigma{=}5/255$ & 83.7 & 83.6 & 89.3 & 88.3 & 87.8 & 85.7 & 84.0 & 79.6 & 86.2 & 84.3 \\
\bottomrule
\end{tabular}}
\end{table}

\begin{table}[!t]
\centering
\caption{Real-video source.  $^\dagger$STALL calibrates on VATEX real videos, which are drawn from Kinetics-600, a superset of the Kinetics-400 classes.}
\label{tab:abl-real}
\scriptsize
\setlength{\tabcolsep}{1.2pt}
\renewcommand{\arraystretch}{1.1}
\scalebox{1.11}{%
\begin{tabular}{@{}l*{6}{c}@{}}
\toprule
 & \multicolumn{2}{c}{EvalC} & \multicolumn{2}{c}{VPhy2} & \multicolumn{2}{c}{Avg} \\
\cmidrule(lr){2-3}\cmidrule(lr){4-5}\cmidrule(lr){6-7}
Detector & MSR-VTT & K400 & MSR-VTT & K400 & MSR-VTT & K400 \\
\midrule
\method{} & \first{90.5} & \second{85.2} & \first{85.0} & \second{73.2} & \first{87.8} & \second{79.2} \\
\midrule
D3-L2 & 79.2 & 81.4 & 68.8 & 62.6 & 74.0 & 72.0 \\
D3-cos & 79.4 & 83.1 & \second{69.1} & 65.5 & \second{74.3} & 74.3 \\
STALL$^\dagger$ & \second{83.5} & \first{94.4} & 56.2 & \first{78.4} & 69.9 & \first{86.4} \\
Over-Coherence & 65.0 & 77.4 & 58.7 & 65.3 & 61.9 & 71.4 \\
\bottomrule
\vspace{-0.1in}
\end{tabular}}
\end{table}

\noindent $\blacksquare$\ \textbf{Effect of Encoder Types.}
We tried six frozen encoders, three self-supervised (DINOv3, DINOv2, V-JEPA~2.1) and three language-supervised (CLIP, SigLIP2, X-CLIP) in Table~\ref{tab:abl-repr}. All language based encoders ended up performing worse than self-supervised encoders, indicating that language supervision adds little value to the task of generated video detection. DINOv3 performs best, and we use it as our default encoder.

\begin{figure}[!t]
    \centering
    \includegraphics[width=\linewidth]{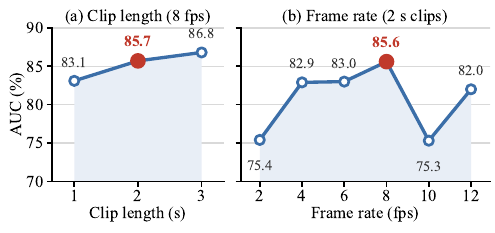}
    \caption{AUC of \method{} on AIGVDBench versus (a) clip length, on videos of at least 3\,s, and (b) frame rate. Red: default setting.}
    \label{fig:abl-fps}
\end{figure}

\noindent $\blacksquare$\ \textbf{Effect of Clip Length and Frame Rate.} LENS uses variability in the temporal evolution of the residual statistics as a measure to detect generated videos, so we expect the length of the video and the frame rate has important roles to play. A longer video provides a longer sequence of $W_t$'s to calculate the variability, so it adds a reliable signal. Similarly, if the frame rate is too low, the temporal evolution of $W_t$'s may be too coarse to capture the smooth divergence phenomenon. In the case of too high frame rate, the frames may introduce too much redundancy and the temporal evolution of $W_t$'s may be too smooth to capture the smooth divergence phenomenon. We test these hypotheses in Fig.~\ref{fig:abl-fps}. As expected, AUC for LENS increases with clip length, and similarly attains a peak value at 8\ fps in frame rate comparison.

\noindent $\blacksquare$\ \textbf{Robustness Against Common Video Degradations.} We check the robustness of \method{} under various common video degradations. Towards this, we apply center cropping, Gaussian blur and Gaussian noise with varying strengths to the input videos. Results in Table~\ref{tab:abl-robust} show that the average AUC and AP score of LENS drop by at most $1.3$ and $0.6$ points, respectively, demonstrating strong robustness of \method{} against common frame perturbations.

\noindent $\blacksquare$\ \textbf{Effect of Real-video source.} Since AUC measures how well generated videos are separated from real ones, a detector's score depends on the real videos as much as on the generated ones, and a detector calibrated on real data may be favored when the test real videos resemble that data. We check whether the results depend on the real videos used for comparison by replacing MSR-VTT with Kinetics-400~\cite{kay2017kinetics}, keeping the generated videos fixed (Table~\ref{tab:abl-real}). \method{} stays ahead of D3 and Over-Coherence on both real-video sets; only STALL overtakes it, and only on Kinetics-400. This is expected: STALL calibrates on VATEX~\cite{wang2019vatex}, which is drawn from Kinetics-600, a superset of Kinetics-400. So on Kinetics-400 it is tested on real videos from its own calibration distribution. On MSR-VTT, unseen by all detectors, \method{} leads STALL by 17.9 points, without using any real videos for calibration.

\noindent $\blacksquare$\ \textbf{Ablation on Additional Hyperparameters.} We add further ablations on the remaining design choices of \method{} -- the temperature $\tau$ of the self-similarity descriptor, whether the center patch is included in the descriptor, the size of the temporal search window, and the size of the spatial neighborhood. Varying each of them changes the average AUC by at most 2.5 points, showing that \method{} does not rely on careful tuning (Tables~\ref{tab:supp-tau}, \ref{tab:supp-window} and~\ref{tab:supp-kw} in the appendix).

\section{Conclusion and Limitations}
\label{sec:conclusion}
We propose \method{}, a training-free AI-generated video detector that uses the temporal evolution of patch-level neighborhood relation statistics as a signature to separate generated videos from real ones.
Crucially, its frame-level descriptor is motion discounted and built hierarchically -- from patch-level relation warping to residual statistics aggregated over the frame.
Across four benchmarks covering diverse generators and real-video sources, \method{} outperforms all SOTA baselines, and remains robust to common video degradations and the choice of real videos.  While \method{} drops on AR-diffusion generators, its strong performance on diffusion, flow models raises an intriguing insight - we infer that generators which jointly denoise or generate all frames make the evolution of local residual statistics smoother than in real videos. However, this conclusion rests on an empirical signature for which we do not yet have a theoretical account; formalizing it is an important next step.

\clearpage

\makeatletter\global\@colroom\@colht\global\vsize\@colht\makeatother
{
    \small
    \bibliographystyle{ieeenat_fullname}
    \bibliography{references}
}

\clearpage
\appendix
\twocolumn[
  \centering
  \Large
  \textbf{\thetitle}\\
  \vspace{0.5em}Appendix \\
\vspace{0.5cm}
]

\ifdefined\lemma\else\newtheorem{lemma}{Lemma}\fi

\section{The Residual Statistics}
\label{supp:theory}

In the main text, we use the Wasserstein-1 distance to measure the evolution of the residual statistics in Eq.~\eqref{eq:wasserstein}. In this section, we give a more detailed derivation of the per-location decomposition of $U_t$ into $W_t$ and $R_t$ (Eq.~\eqref{eq:u-decomp} of the main paper) and show how $U_t$ relates to $W_t$. We also give two standard results on the Wasserstein-1 distance in one dimension that Eq.~\eqref{eq:wasserstein} relies on (that $W_1$ in 1-D can be efficiently computed via sorting/ranking).

Throughout, we use $\Omega$ to denote the patch grid with $n=|\Omega|$ locations,
$d_t(p)\ge0$ is the residual of patch $p$ at transition $t$, $\mu_t$ is the
empirical distribution of the residuals of transition $t$
(Eq.~\eqref{eq:residual-set}), $D_t^{(m)}$ is the $m$-th smallest value in
$\{d_t(p)\}_{p\in\Omega}$, $W_t=W_1(\mu_t,\mu_{t+1})$ as in
Eq.~\eqref{eq:wasserstein}, and $U_t$ and $R_t$ are as in
Eqs.~\eqref{eq:per-location} and~\eqref{eq:u-decomp}.

\subsection{Wasserstein-1 distance in one dimension}

For completeness, we state the two standard results without proof; they are given in~\cite[Lemma~4.2, Theorems~2.9 and~2.10]{bobkov2019onedimensional} and~\cite[Remarks~2.28 and~2.30]{peyré2020computationaloptimaltransport}.

\begin{lemma}[Sorted matching \cite{bobkov2019onedimensional}]
\label{lem:app-sorted}
Let $x_1,\dots,x_n\in\mathbb{R}$ and $y_1,\dots,y_n\in\mathbb{R}$ be two collections of $n$ real numbers, not necessarily distinct, and let $\mu=\frac1n\sum_{i}\delta_{x_i}$ and $\nu=\frac1n\sum_{j}\delta_{y_j}$ be their uniform empirical distributions. Denote the sorted values by $x_{(1)}\le\dots\le x_{(n)}$ and $y_{(1)}\le\dots\le y_{(n)}$. Then, for every $p\ge1$,
\[
W_p^p(\mu,\nu)=\frac1n\sum_{k=1}^{n}\bigl|x_{(k)}-y_{(k)}\bigr|^p.
\]
In particular, $W_1(\mu,\nu)=\frac1n\sum_{k=1}^{n}|x_{(k)}-y_{(k)}|$.
\end{lemma}

\begin{lemma}[Quantile and CDF forms \cite{peyré2020computationaloptimaltransport}]
\label{lem:app-quantile}
Let $\mu$ and $\nu$ be probability measures on $\mathbb{R}$ with finite first moments, with cumulative distribution functions $F_\mu,F_\nu$ and quantile functions $F_\mu^{-1},F_\nu^{-1}$. Then
\begin{align*}
W_1(\mu,\nu)&=\int_0^1\bigl|F_\mu^{-1}(u)-F_\nu^{-1}(u)\bigr|\,du\\
&=\int_{\mathbb{R}}\bigl|F_\mu(x)-F_\nu(x)\bigr|\,dx.
\end{align*}
\end{lemma}

Lemma~\ref{lem:app-quantile} also gives us a useful geometric picture. For a uniform empirical measure with $n$ atoms, the quantile function is a step function that equals $x_{(m)}$ on $\bigl(\frac{m-1}{n},\frac{m}{n}\bigr]$, so Lemma~\ref{lem:app-quantile} recovers Lemma~\ref{lem:app-sorted} for $p=1$. Consequently, when we plot the sorted vector $D_t$ against $m/n$, we are plotting the quantile function of $\mu_t$, and $W_1(\mu_t,\mu_{t+1})$ is simply the area between two consecutive sorted curves.

\subsection{\texorpdfstring{Proof of $U_t=W_t+R_t$ with $R_t\ge0$}{Proof of the per-location decomposition}}
\label{supp:u-decomp}

We show that $W_t\le U_t$, so that $R_t=U_t-W_t\ge0$ in Eq.~\eqref{eq:u-decomp}. More generally, for every permutation $\pi$ of $\Omega$,
\begin{equation}
W_t\le\frac1n\sum_{p\in\Omega}\bigl|d_t(p)-d_{t+1}(\pi(p))\bigr|.
\label{eq:perm-bound}
\end{equation}
\noindent\textit{Proof.} By definition, $W_1(\mu_t,\mu_{t+1})=\inf_{\gamma}\int|x-y|\,d\gamma(x,y)$, where $\gamma$ ranges over the couplings of $\mu_t$ and $\mu_{t+1}$, \ie, the probability measures on $\mathbb{R}^2$ whose marginals are $\mu_t$ and $\mu_{t+1}$~\cite{peyré2020computationaloptimaltransport}. For a permutation $\pi$ of $\Omega$, let
$\gamma_\pi=\frac1n\sum_{p\in\Omega}\delta_{(d_t(p),\,d_{t+1}(\pi(p)))}$. Its first marginal is $\frac1n\sum_p\delta_{d_t(p)}=\mu_t$, and, since $\pi$ is a bijection of $\Omega$, its second marginal is $\frac1n\sum_p\delta_{d_{t+1}(\pi(p))}=\frac1n\sum_q\delta_{d_{t+1}(q)}=\mu_{t+1}$. Hence $\gamma_\pi$ is a coupling of $\mu_t$ and $\mu_{t+1}$, and
\begin{align*}
W_t&\le\int|x-y|\,d\gamma_\pi(x,y)\\
&=\frac1n\sum_{p\in\Omega}\bigl|d_t(p)-d_{t+1}(\pi(p))\bigr|.
\end{align*}
Taking $\pi$ as the identity gives $W_t\le U_t$.
\hfill$\square$

\begin{table}[!t]
\centering
\vspace{0.3pt}
\caption{Descriptor temperature. Mean AUC and AP (\%).}
\label{tab:supp-tau}
\scriptsize
\setlength{\tabcolsep}{2.4pt}
\begin{tabular}{@{}l*{10}{c}@{}}
\toprule
 & \multicolumn{2}{c}{AIGVD} & \multicolumn{2}{c}{EvalC} & \multicolumn{2}{c}{GenV} & \multicolumn{2}{c}{VPhy2} & \multicolumn{2}{c}{Avg} \\
\cmidrule(lr){2-3}\cmidrule(lr){4-5}\cmidrule(lr){6-7}\cmidrule(lr){8-9}\cmidrule(lr){10-11}
Variant & AUC & AP & AUC & AP & AUC & AP & AUC & AP & AUC & AP \\
\midrule
$\tau=0.1$(\method{}) & \first{85.6} & \first{86.0} & \first{90.5} & \first{87.1} & \second{88.9} & \first{86.0} & \first{85.0} & \first{78.3} & \first{87.5} & \first{84.4} \\
$\tau=0.03$ & 82.4 & 84.1 & 88.1 & 84.2 & 86.6 & 82.9 & 82.9 & 74.8 & 85.0 & 81.5 \\
$\tau=0.3$ & \second{85.1} & 84.8 & 89.9 & \second{86.8} & 87.7 & 85.3 & 81.8 & \second{75.9} & 86.1 & 83.2 \\
$\tau=1.0$ & 84.7 & 84.4 & 89.4 & 86.4 & 87.0 & 84.8 & 80.2 & 74.6 & 85.3 & 82.5 \\
\bottomrule
\end{tabular}
\end{table}

\begin{table}[!t]
\centering
\caption{Temporal search window. Mean AUC and AP (\%).}
\label{tab:supp-window}
\scriptsize
\setlength{\tabcolsep}{2.4pt}
\begin{tabular}{@{}l*{10}{c}@{}}
\toprule
 & \multicolumn{2}{c}{AIGVD} & \multicolumn{2}{c}{EvalC} & \multicolumn{2}{c}{GenV} & \multicolumn{2}{c}{VPhy2} & \multicolumn{2}{c}{Avg} \\
\cmidrule(lr){2-3}\cmidrule(lr){4-5}\cmidrule(lr){6-7}\cmidrule(lr){8-9}\cmidrule(lr){10-11}
Variant & AUC & AP & AUC & AP & AUC & AP & AUC & AP & AUC & AP \\
\midrule
$5{\times}5$ (\method{}) & \first{85.6} & \first{86.0} & \second{90.5} & \first{87.1} & \second{88.9} & \second{86.0} & \first{85.0} & \first{78.3} & \first{87.5} & \first{84.4} \\
$3{\times}3$ & \second{85.3} & \second{85.7} & \first{90.7} & \first{87.1} & \first{89.2} & \first{86.3} & \second{84.8} & \second{78.1} & \first{87.5} & \second{84.3} \\
$1{\times}1$  & 84.1 & 85.0 & 89.8 & \second{86.4} & 88.3 & 85.8 & 80.7 & 74.5 & \second{85.7} & 82.9 \\
\bottomrule
\end{tabular}
\end{table}
\begin{table*}[!t]
\centering
\caption{Neighborhood size $k$, search window $w$ and center cell. Mean AUC and AP (\%).}
\label{tab:supp-kw}
\footnotesize
\setlength{\tabcolsep}{2.4pt}
\begin{tabular}{@{}l*{10}{c}@{}}
\toprule
 & \multicolumn{2}{c}{AIGVD} & \multicolumn{2}{c}{EvalC} & \multicolumn{2}{c}{GenV} & \multicolumn{2}{c}{VPhy2} & \multicolumn{2}{c}{Avg} \\
\cmidrule(lr){2-3}\cmidrule(lr){4-5}\cmidrule(lr){6-7}\cmidrule(lr){8-9}\cmidrule(lr){10-11}
Setting & AUC & AP & AUC & AP & AUC & AP & AUC & AP & AUC & AP \\
\midrule
\multicolumn{11}{@{}l}{\textit{Center cell kept}} \\
$k{=}3$, $w{=}3$ & 84.2 & 85.1 & 90.5 & 85.9 & \second{88.9} & 85.0 & 82.6 & 74.6 & 86.5 & 82.6 \\
$k{=}3$, $w{=}5$ & 84.5 & 85.2 & 90.3 & 86.0 & 88.7 & 84.8 & 83.0 & 75.0 & 86.6 & 82.7 \\
$k{=}5$, $w{=}3$ & 84.1 & 85.0 & 90.5 & 86.1 & \second{88.9} & 85.1 & 81.9 & 74.0 & 86.3 & 82.6 \\
$k{=}5$, $w{=}5$ & 84.2 & 85.1 & 90.4 & 86.1 & 88.6 & 84.9 & 82.0 & 74.1 & 86.3 & 82.6 \\
\midrule
\multicolumn{11}{@{}l}{\textit{Center cell excluded}} \\
$k{=}3$, $w{=}3$ & 85.5 & \second{85.6} & \second{90.8} & \second{86.7} & 88.8 & 85.3 & \second{83.9} & \second{76.8} & \first{87.3} & 83.6 \\
$k{=}3$, $w{=}5$ (\method{}) & \first{85.8} & \first{85.8} & 90.7 & \second{86.7} & 88.6 & 85.2 & \first{84.3} & \first{77.4} & \first{87.3} & \first{83.8} \\
$k{=}5$, $w{=}3$ & 85.4 & 85.4 & \first{90.9} & \first{87.0} & \first{89.1} & \first{85.7} & 83.2 & 76.2 & \second{87.2} & 83.6 \\
$k{=}5$, $w{=}5$ & \second{85.6} & \second{85.6} & \second{90.8} & \first{87.0} & 88.8 & \second{85.5} & 83.6 & 76.6 & \second{87.2} & \second{83.7} \\
\bottomrule
\end{tabular}
\end{table*}

\newpage
\section{Pseudo Code}
We present the pseudo code for our implementations detailedly.
\begin{algorithm}[hbt]
\caption{\method{} score of one video}
\label{alg:lens}
\small
\begin{algorithmic}[1]
\REQUIRE frames $I_1,\ldots,I_T$; frozen encoder $\Phi$; neighborhood size $k$ ($=3$); search radius $r$ ($=2$, \ie $5{\times}5$); temperature $\tau$ ($=0.1$)
\ENSURE video score $S_{\method}$
\STATE \textit{// 1. Patch features}
\FOR{$t=1$ to $T$}
    \STATE $\{f_t(p)\}_{p\in\Omega}\leftarrow\Phi(I_t)$ \hfill $\triangleright$ $|\Omega|=14{\times}14$
    \STATE $f_t(p)\leftarrow f_t(p)/\|f_t(p)\|_2$ for all $p\in\Omega$
\ENDFOR
\STATE \textit{// 2. Local affinity descriptors}
\FOR{$t=1$ to $T$ \textbf{and} each $p\in\Omega$}
    \STATE $\mathcal{N}_k(p)\leftarrow$ in-grid $k{\times}k$ neighbors, \textbf{w/o} $p$
    \STATE $\ell_t(p,q)\leftarrow\operatorname{softmax}_{q\in\mathcal{N}_k(p)}\bigl(\langle f_t(p),f_t(q)\rangle/\tau\bigr)$
\ENDFOR
\STATE \textit{// 3. Best-neighbor temporal matching}
\FOR{$t=1$ to $T-1$}
    \FOR{each $p\in\Omega$}
        \STATE $\mathcal{W}_r(p)\leftarrow$ $(2r{+}1){\times}(2r{+}1)$ window at $p$ in frame $t{+}1$
        \STATE $d_t(p)\leftarrow\min_{q\in\mathcal{W}_r(p)} D_{\mathrm{JS}}\bigl(\ell_t(p),\ell_{t+1}(q)\bigr)$
    \ENDFOR
    \STATE $D_t\leftarrow\operatorname{sort}\bigl(\{d_t(p)\}_{p\in\Omega}\bigr)$ \hfill $\triangleright$ ascending
\ENDFOR
\STATE \textit{// 4. Temporal distributional drift}
\FOR{$t=1$ to $T-2$}
    \STATE $W_t\leftarrow\frac{1}{|\Omega|}\sum_{m=1}^{|\Omega|}\bigl|D_t^{(m)}-D_{t+1}^{(m)}\bigr|$ \hfill $\triangleright$ $W_1$
\ENDFOR
\STATE \textbf{return} $S_{\method}\leftarrow\frac{1}{T-2}\sum_{t=1}^{T-2}W_t$
\end{algorithmic}
\end{algorithm}

\section{Motion measurement}
\label{supp:motion}

The optical-flow magnitude used in Fig.~\ref{fig:shuffle-motion} of the main paper is computed as follows. We estimate dense optical flow with
SEA-RAFT~\cite{wang2024searaft} on the same 16 frames used by \method{}, preprocessed identically
but resized to $448\times448$. For each $t$ we compute the forward
flow $\mathbf{v}_t$ from frame $t$ to $t+1$, average its magnitude
$\|\mathbf{v}_t(x)\|_2$ over the $32\times32$-pixel cell of each patch,
and rescale to pixels of the $224\times224$ model input, giving a per-patch
motion map $m_t(p)$ on the same $14\times14$ grid. The motion of a video is
$m=\frac{1}{(T-1)\,n}\sum_{t,p}m_t(p)$. At the transition level, the motion
paired with $(W_t,R_t)$ is the mean of $\bar m_t$ and $\bar m_{t+1}$, where
$\bar m_t$ averages $m_t(p)$ over patches.

\section{More ablation results}
\label{supp:ablation}
Unless stated otherwise, the ablations use a subset of each benchmark with up to 500 fake videos per generator and we pair them with the same number of random real videos. We change one component of the default setting at a time. Summary tables report the mean AUC and AP (\%) over the generators of each benchmark. In all tables the default setting is marked with (\method{}); in each column the best value is in bold on a green background and the second best is on an orange background.

\noindent $\blacksquare$\ \textbf{Descriptor temperature.} The temperature $\tau$ in Eq.~\eqref{similar} of the main paper sets how sharp the affinity descriptor $\ell_t(p)$ is. Table~\ref{tab:supp-tau} shows that $\tau=0.1$ is best on every benchmark. A sharper softmax ($\tau=0.03$) lowers the mean AUC by 2.5 points: the descriptor becomes nearly one-hot, so the residuals mostly record whether the most similar neighbor changed and become sensitive to feature noise. A flatter softmax ($\tau\ge0.3$) lowers it by 1.4 to 2.2 points, mostly on VideoPhy-2. Nearly uniform descriptors make the best-neighbor matching ambiguous and weaken motion compensation. With $\tau=1.0$, VideoPhy-2 drops to 80.2 AUC, close to the 80.7 obtained without any search.

\noindent $\blacksquare$\ \textbf{Search window.} Content moves between frames, so we match $\ell_t(p)$ to the closest descriptor in a window around $p$ in frame $t{+}1$ (Eqs.~\eqref{eq:js}--\eqref{eq:best-match}). The residual then measures how the local structure changes. Table~\ref{tab:supp-window} shows that removing the search lowers the mean AUC from 87.5 to 85.7, almost entirely on VideoPhy-2 (80.7 vs.\ 85.0). $3{\times}3$ and $5{\times}5$ windows perform the same on average, since at 8\,fps most displacements are small relatively.

\noindent $\blacksquare$\ \textbf{Neighborhood size and center cell.} These runs use the full test sets of Table~\ref{tab:video-macro-results} of the main paper (Table~\ref{tab:supp-kw}), where $k$ is the side of the spatial neighborhood and $w$ is the side of the temporal search window. All eight combinations lie within 1.0 point of mean AUC. Excluding the center cell is better for every $(k,w)$, by 0.7 to 0.9 points. Since the features are normalized, the affinity of the center is always 1, so it takes a large, nearly fixed share of the softmax mass while carrying no information about the neighbors. $k=3$ is slightly better than $k=5$, likely because a $5{\times}5$ neighborhood on a $14{\times}14$ grid includes patches that are only weakly related to $p$.

\section{Dataset Details}
We describe below the different datasets used in the paper.
\subsection{GenVideo}

Following STALL~\cite{hayun2026trainingfreedetectiongeneratedvideos}, we use the original MSR-VTT~\cite{xu2016msrvtt} videos rather than the downsampled version. For all generators, we sample 2\,s clips at a fixed rate of 8\,fps, with two exceptions: we use 1\,s clips for HotShot and 1.82\,s clips for MoonValley, both at 8\,fps. Table~\ref{tab:supp-genvideo-stats} summarizes the statistics of the data used in our evaluations.

\subsection{AIGVDBench}
We use the closed-source subset of AIGVDBench~\cite{ma2026onestopsolutionaigeneratedvideo}. As for GenVideo, we sample 2\,s clips at a fixed rate of 8\,fps for all generators. Table~\ref{tab:supp-aigvdbench-stats} summarizes the statistics of the data used in our evaluations.

\subsection{EvalCrafter}
EvalCrafter~\cite{liu2024evalcrafterbenchmarkingevaluatinglarge} contains only generated videos, from ten generator subsets that include two release versions each of Gen-2 and Pika. Table~\ref{tab:supp-evalcrafter-stats} summarizes the statistics. For Hotshot and MoonValley, we use 1\,s and 1.82\,s clips, both at 8\,fps

\subsection{VideoPhy-2}
VideoPhy-2~\cite{bansal2025videophy2challengingactioncentricphysical} also contains only generated videos, produced by seven generators. Table~\ref{tab:supp-videophy2-stats} summarizes the statistics.

\subsection{Kinetics-400}
For the real-video source ablation, we replace the 500 MSR-VTT real videos with 500 Kinetics-400~\cite{kay2017kinetics} training videos and keep the generated videos unchanged. Table~\ref{tab:supp-k400-stats} summarizes the statistics of these videos.

\subsection{Generator Types}
\label{sec:supp-gen-types}

The test sets cover generators built on different generation methods. We group the 37 generator subsets of Tables~\ref{tab:supp-genvideo-stats}--\ref{tab:supp-videophy2-stats} by the method described in each generator's paper or technical report (Table~\ref{tab:supp-gen-types}). \emph{Diffusion} includes latent and pixel video diffusion models and diffusion transformers, as well as the closed-source Sora, Kling, and Gen-2, which are publicly described as diffusion models. \emph{Flow matching} includes HunyuanVideo and Wan2.1. \emph{Autoregressive} includes CausVid, which generates frame chunks block-causally with a diffusion transformer. The remaining generators form the \emph{closed-source/unsure} group: commercial products whose architecture is not documented, Floor33 and MorphStudio, Open-Sora in AIGVDBench, whose videos come from several versions that use either diffusion (v1.0/1.1) or rectified flow (v1.2 and later), and WildScrape, which collects clips from the project pages of about 20 methods.

\begin{figure*}[!t]
    \centering
    \includegraphics[width=0.4\textwidth]{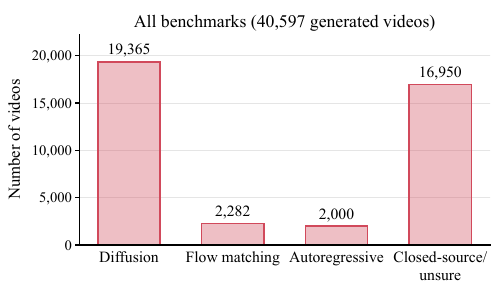}
    \caption{\textbf{Generated videos by generation method}, summed over the four benchmarks.}
    \label{fig:video-types}
\end{figure*}

Fig.~\ref{fig:video-types} shows the number of generated videos in each group: 19{,}365 diffusion, 2{,}282 flow matching, 2{,}000 autoregressive, and 16{,}950 closed-source or unsure, out of 40{,}597 generated videos.

\begin{table*}[!t]
\centering
\caption{\textbf{Comprehensive statistics of the GenVideo~\cite{chen2024demamba} dataset used in our evaluations.}}
\label{tab:supp-genvideo-stats}
\small
\setlength{\tabcolsep}{6pt}
\begin{tabular}{@{}llcccr@{}}
\toprule
Video Source & Type & Length Range (s) & Resolution & FPS Range & Total Count \\
\midrule
MSR-VTT~\cite{xu2016msrvtt}         & Real & 10--30 & $320{\times}240$                    & 10--30 & 1400 \\
Crafter~\cite{chen2024videocrafter1}        & Fake & 2      & $1024{\times}576$                   & 8      & 188  \\
Gen2~\cite{esser2023structure}              & Fake & 4      & $896{\times}504$--$1408{\times}768$ & 24     & 1380 \\
Lavie~\cite{wang2025lavie}            & Fake & 2--3   & $512{\times}320$                    & 8--24  & 1400 \\
ModelScope~\cite{wang2023modelscope}  & Fake & 4      & $448{\times}256$--$1280{\times}720$ & 8      & 700  \\
MorphStudio~\cite{morphstudio2023} & Fake & 2     & $1024{\times}576$                   & 8      & 700  \\
Show\_1~\cite{zhang2025show1}          & Fake & 4      & $576{\times}320$                    & 8      & 700  \\
Sora~\cite{brooks2024sora}              & Fake & 9--60  & $512{\times}512$--$1920{\times}1088$ & 30    & 56   \\
WildScrape~\cite{chen2024demamba}  & Fake & 2--251 & $256{\times}256$--$2286{\times}1120$ & 8--45 & 507  \\
HotShot~\cite{hotshot2023}        & Fake & 1     & $672{\times}384$                    & 8      & 700  \\
MoonValley~\cite{moonvalley2024}  & Fake & 1.82   & $1184{\times}672$                   & 50     & 626  \\

\bottomrule
\end{tabular}
\end{table*}

\begin{figure*}[!t]
  \centering
  \includegraphics[width=\textwidth]{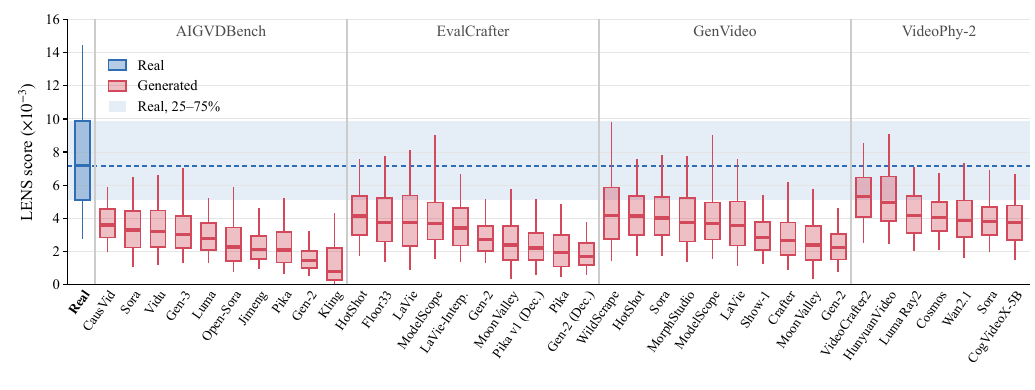}
  \caption{\textbf{LENS scores of real and generated videos} ($\times10^{-3}$). Each box is one set of test videos; the shaded band and dashed line mark the interquartile range and median of the real scores.}\label{fig:lens-score-all}
\end{figure*}

\section{LENS Score Distributions}
\label{sec:supp-score-dist}

Fig.~\ref{fig:lens-score-all} shows the LENS score of every test video. Each box summarizes the per-video score ($\times10^{-3}$; lower means more likely generated) of one set of test videos: the box spans the 25th to 75th percentiles, the thick line is the median, and the whiskers extend from the 5th to the 95th percentile; outliers are not shown. Real (blue) pools the 2{,}000 real test videos of AIGVDBench and the MSR-VTT videos used as real videos in EvalCrafter, GenVideo and VideoPhy-2. Each red box is one of the 37 generator subsets with all of its test videos, grouped by benchmark and sorted by median score within each benchmark. The shaded band marks the 25th to 75th percentiles of the real scores and the dashed line their median.

For all 37 generator subsets, generated videos score lower than real videos: the median score of a generator ranges from 0.79 to 5.32 ($\times10^{-3}$), whereas the median real video scores 7.18. For 36 of the 37 generators, the median also lies below the 25th percentile of the real scores. Of the 40{,}597 generated videos, 96.3\% score below the median real video, and 94.1\% of the 8{,}391 real videos score above the median generated video.

\section{Visual Results}
\label{sec:supp-visual}

\begin{figure*}
    \centering
    \includegraphics[width=\textwidth]{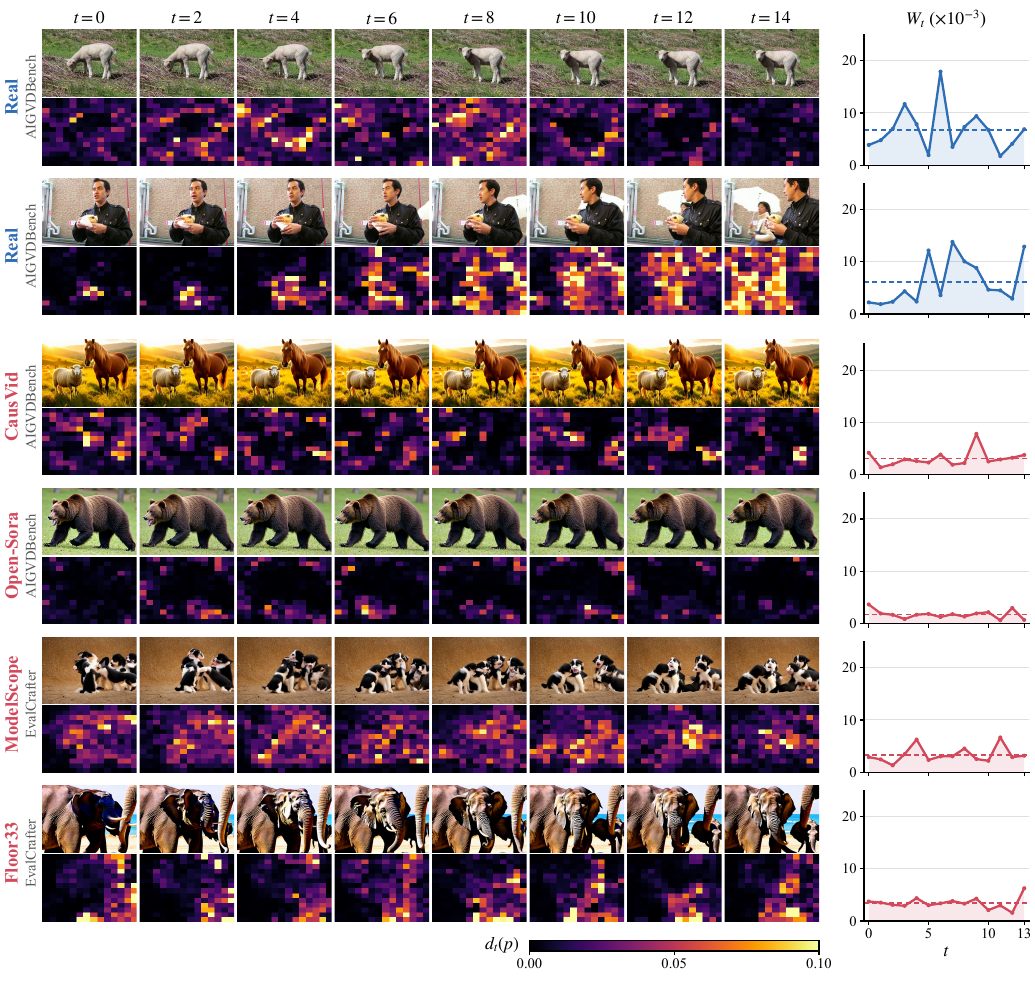}
    \caption{\textbf{Residual maps of real and generated videos (1/2).} Frames, per-patch residual $d_t(p)$, and drift $W_t$ ($\times10^{-3}$) of each video; blue: real, red: generated.}
    \label{fig:supp-patchmaps-1}
\end{figure*}

\begin{figure*}
    \centering
    \includegraphics[width=\textwidth]{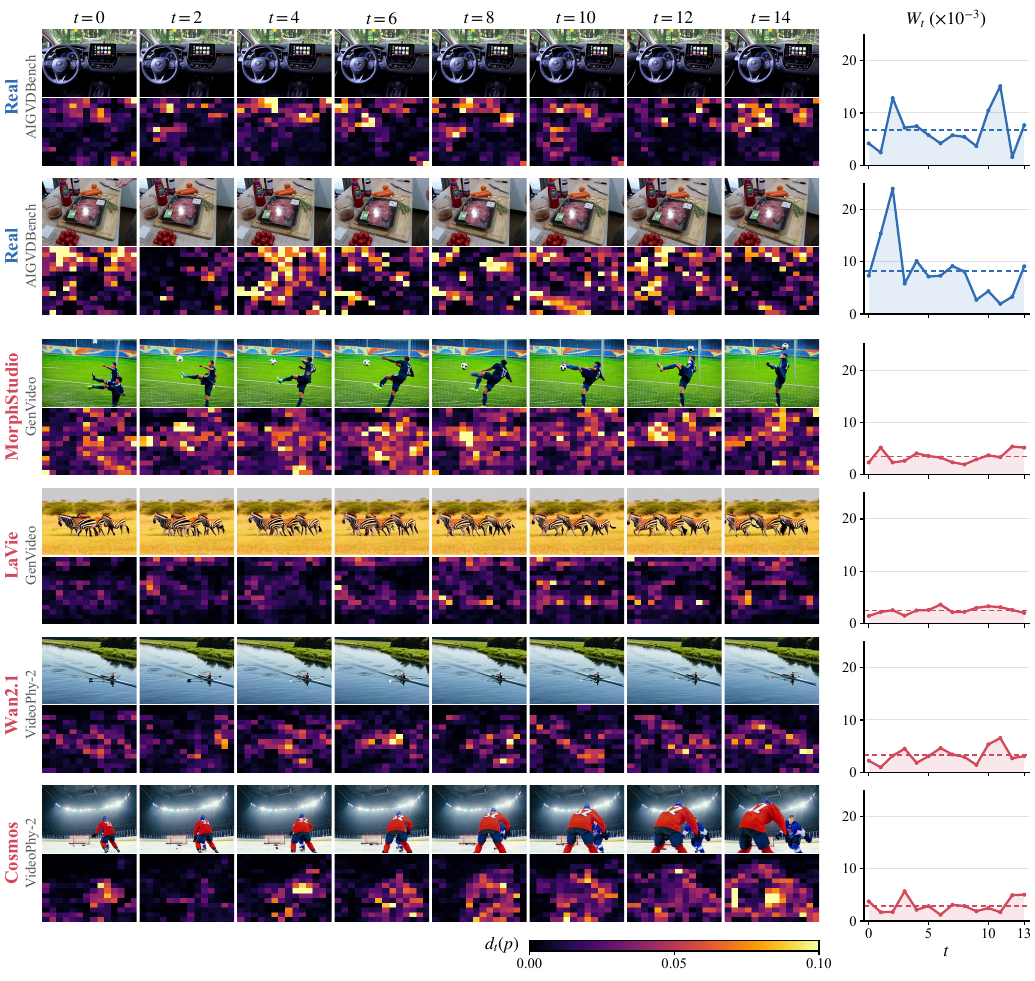}
    \caption{\textbf{Residual maps of real and generated videos (2/2).} Frames, per-patch residual $d_t(p)$, and drift $W_t$ ($\times10^{-3}$) of each video; blue: real, red: generated.}
    \label{fig:supp-patchmaps-2}
\end{figure*}

Figs.~\ref{fig:supp-patchmaps-1} and~\ref{fig:supp-patchmaps-2} extend the residual maps of Fig.~\ref{fig:qualitive_heatmaps} of the main paper to more videos and generators. Each figure shows two real videos from AIGVDBench (blue) and four generated videos (red) from different generators and benchmarks. For each video, the top strip shows frames $t=0,2,\ldots,14$ of the 16 sampled frames, the strip below shows the residual $d_t(p)$ on the $14{\times}14$ grid with a common color scale, and the right plot shows the drift $W_t$ ($\times10^{-3}$), with the dashed line marking its mean (the LENS score).

The real videos have spatially irregular residuals that change from one transition to the next, and their drift $W_t$ is high. The generated videos have a low $W_t$ that stays mostly below 5 ($\times10^{-3}$), which gives them a low LENS score. This pattern is consistent across the generators shown, in line with the score distributions in Fig.~\ref{fig:lens-score-all}.

\begin{table*}[!t]
\centering
\caption{\textbf{Comprehensive statistics of the AIGVDBench~\cite{ma2026onestopsolutionaigeneratedvideo} (closed-source subset) dataset used in our evaluations.}}
\label{tab:supp-aigvdbench-stats}
\small
\setlength{\tabcolsep}{6pt}
\begin{tabular}{@{}llcccr@{}}
\toprule
Video Source & Type & Length Range (s) & Resolution & FPS Range & Total Count \\
\midrule
AIGVDBench~\cite{ma2026onestopsolutionaigeneratedvideo} & Real & 2.67--54 & $1906{\times}1080$--$1920{\times}1080$ & 24--30 & 2000 \\
CausVid~\cite{yin2025causvid} & Fake & 5.33 & $640{\times}352$ & 24 & 2000 \\
Gen-2~\cite{esser2023structure} & Fake & 4--5.87 & $768{\times}448$--$2816{\times}1536$ & 24 & 2000 \\
Gen-3~\cite{runway2024gen3} & Fake & 5.04--1196 & $582{\times}360$--$2542{\times}1080$ & 16--60 & 2000 \\
Jimeng~\cite{bytedance2024jimeng} & Fake & 5.02--12 & $1248{\times}704$--$1024{\times}1024$ & 8--24 & 2000 \\
Kling~\cite{kuaishou2024kling} & Fake & 5.04--10 & $800{\times}1088$--$1764{\times}1176$ & 24--30 & 2000 \\
Luma~\cite{luma2024dreammachine} & Fake & 5.04 & $1360{\times}752$--$1024{\times}1024$ & 24 & 2000 \\
Open-Sora~\cite{zheng2024opensora} & Fake & 5.04--10 & $1024{\times}576$--$3828{\times}2160$ & 16--30 & 2000 \\
Pika~\cite{pikalabs2023pika} & Fake & 3--8.11 & $896{\times}480$--$2560{\times}1440$ & 24 & 2000 \\
Sora~\cite{brooks2024sora} & Fake & 3.8--60 & $270{\times}480$--$1940{\times}1400$ & 24--30 & 2000 \\
Vidu~\cite{bao2024vidu} & Fake & 2--8.03 & $368{\times}672$--$2160{\times}3860$ & 16--32 & 2000 \\
\bottomrule
\end{tabular}
\end{table*}

\begin{table*}[!t]
\centering
\caption{\textbf{Comprehensive statistics of the EvalCrafter~\cite{liu2024evalcrafterbenchmarkingevaluatinglarge} dataset used in our evaluations.}}
\label{tab:supp-evalcrafter-stats}
\small
\setlength{\tabcolsep}{6pt}
\begin{tabular}{@{}llcccr@{}}
\toprule
Video Source & Type & Length Range (s) & Resolution & FPS Range & Total Count \\
\midrule
MSR-VTT~\cite{xu2016msrvtt} & Real & 9.98--30 & $320{\times}240$ & 6--30 & 700 \\
MoonValley~\cite{moonvalley2024} & Fake & 1.82 & $1184{\times}672$ & 50 & 626 \\
Floor33~\cite{liu2024evalcrafterbenchmarkingevaluatinglarge} & Fake & 2 & $1024{\times}576$ & 8 & 700 \\
Gen-2~\cite{esser2023structure} & Fake & 4 & $896{\times}504$--$1408{\times}768$ & 24 & 681 \\
Gen-2 (Dec.)~\cite{esser2023structure} & Fake & 4 & $1408{\times}768$ & 24 & 699 \\
HotShot~\cite{hotshot2023} & Fake & 1 & $672{\times}384$ & 8 & 700 \\
LaVie~\cite{wang2025lavie} & Fake & 2 & $512{\times}320$ & 8 & 700 \\
LaVie-Interp.~\cite{wang2025lavie} & Fake & 2.54 & $512{\times}320$ & 24 & 700 \\
ModelScope~\cite{wang2023modelscope} & Fake & 4 & $448{\times}256$--$1280{\times}720$ & 8 & 700 \\
Pika~\cite{pikalabs2023pika} & Fake & 3 & $1088{\times}612$--$1088{\times}640$ & 24 & 697 \\
Pika v1 (Dec.)~\cite{pikalabs2023pika} & Fake & 3 & $1280{\times}720$ & 24 & 700 \\
\bottomrule
\end{tabular}
\end{table*}

\begin{table*}[!t]
\centering
\caption{\textbf{Comprehensive statistics of the VideoPhy-2~\cite{bansal2025videophy2challengingactioncentricphysical} dataset used in our evaluations.}}
\label{tab:supp-videophy2-stats}
\small
\setlength{\tabcolsep}{6pt}
\begin{tabular}{@{}llcccr@{}}
\toprule
Video Source & Type & Length Range (s) & Resolution & FPS Range & Total Count \\
\midrule
MSR-VTT~\cite{xu2016msrvtt} & Real & 9.62--30 & $320{\times}240$ & 6--30 & 1737 \\
CogVideoX-5B~\cite{yang2025cogvideoxtexttovideodiffusionmodels} & Fake & 6.12 & $720{\times}480$ & 8 & 1737 \\
Cosmos~\cite{agarwal2025cosmos} & Fake & 5.04 & $1280{\times}704$ & 24 & 1673 \\
Luma Ray2~\cite{lumaai2025ray2} & Fake & 5.21 & $1280{\times}720$ & 24 & 394 \\
HunyuanVideo~\cite{kong2025hunyuanvideosystematicframeworklarge} & Fake & 4.07 & $512{\times}320$ & 15 & 1691 \\
Sora~\cite{brooks2024sora} & Fake & 5 & $480{\times}480$ & 30 & 60 \\
VideoCrafter2~\cite{chen2024videocrafter2overcomingdatalimitations} & Fake & 3.2 & $512{\times}320$ & 10 & 591 \\
Wan2.1~\cite{wan2025wan} & Fake & 3.81 & $832{\times}480$ & 16 & 591 \\
\bottomrule
\end{tabular}
\end{table*}

\begin{table*}[!t]
\centering
\caption{\textbf{Comprehensive statistics of the Kinetics-400~\cite{kay2017kinetics} real videos used in the real-video source ablation.}}
\label{tab:supp-k400-stats}
\small
\setlength{\tabcolsep}{6pt}
\begin{tabular}{@{}llcccr@{}}
\toprule
Video Source & Type & Length Range (s) & Resolution & FPS Range & Total Count \\
\midrule
Kinetics-400~\cite{kay2017kinetics} & Real & 2.04--10 & $160{\times}120$--$1280{\times}720$ & 8--30 & 500 \\
\bottomrule
\end{tabular}
\end{table*}

\begin{table*}[!t]
\centering
\caption{\textbf{Generation method of each generator.} A generator that appears in several benchmarks is listed once; Videos counts the generated videos of each group over all benchmarks.}
\label{tab:supp-gen-types}
\small
\begin{tabular}{@{}lp{0.66\textwidth}r@{}}
\toprule
Type & Generators & Videos \\
\midrule
Diffusion & CogVideoX-5B, Cosmos, Crafter, Gen-2, Gen-2 (Dec.), HotShot, Kling, LaVie, LaVie-Interp., ModelScope, Show-1, Sora, VideoCrafter2 & 19{,}365 \\
Flow matching & HunyuanVideo, Wan2.1 & 2{,}282 \\
Autoregressive & CausVid & 2{,}000 \\
Closed-source/unsure & Floor33, Gen-3, Jimeng, Luma, Luma Ray2, MoonValley, MorphStudio, Open-Sora, Pika, Pika v1 (Dec.), Vidu, WildScrape & 16{,}950 \\
\bottomrule
\end{tabular}
\end{table*}

\end{document}